\documentclass{ecpreprint}

\title{ExperienceCompiler: Grounding Agent Experience in Verified Instances}
\shorttitle{ExperienceCompiler: Grounding Agent Experience in Verified Instances}

\author{Hongjun Xu \qquad Jiaxin Bai}
\affiliation{Department of Computer Science, Hong Kong Baptist University}
\correspondence{\{cshjxu, jbai\}@comp.hkbu.edu.hk}
\codeurl{https://github.com/HKBU-KnowComp/ExperienceCompiler}
\projecturl{https://hkbu-knowcomp.github.io/ExperienceCompiler/}
\hfurl{https://huggingface.co/datasets/HKBU-KnowComp/experiencecompiler-data}

\abstract{%
Agents that solve recurring tasks in stateful environments reuse past work as text rules, retrieved trajectories, or synthesized functions, but a reusable item is rarely kept linked to the executions it came from. Without that link, gains are hard to attribute, revisions break earlier callers, and tools are called outside their scope. We present \system, which stores each solved request with its initial state, executable trace, and verified final state as an experience instance, and compiles clusters of related instances into parameterized tools that stay linked to their sources. Every revision is replayed against all instances behind a tool, and applicability conditions are derived from the same instances. On WorkBench Revisited, where a strong model builds the library and a weaker model uses it, verified code lifts task success by more than 50 points over prose summaries, and compiled tools match raw-code accuracy with 38.5\% to 72.5\% fewer completion tokens. Incremental revision reproduces all 47 linked instances in the GLM-5.3 library where matched-budget recompilation reproduces 30. Routing each request by whether it resembles the instances behind a tool reaches 84.9\% and 81.3\% task success on Qwen3-480B and Qwen2.5-72B, ahead of all 11 external baselines. On $\tau^2$-bench retail with DeepSeek-V4-Flash, applicability conditions raise database success from 68.3\% to 78.3\%.
}

\begin{document}

\makepreprinttitle

\section{Introduction}
\label{sec:intro}

LLM agents increasingly act on persistent external state: they edit spreadsheets, query and update databases, and call tools whose effects outlive a single step~\citep{wang2024codeact,workbench2024,barres2025tau2}. Tasks in these settings recur with shared structure, so the executions an agent has already completed are a natural source of reusable knowledge. A growing line of work therefore turns past executions into a persistent library that later runs consult~\citep{autoharness2026,metaharness2026,ahe2026,evoharness2026,harnessupdate2026}.

Existing work stores this experience in three forms. Some systems distill traces into natural-language rules and playbooks~\citep{expel2024,agentworkflowmemory2024,reasoningbank2026,trace2skill2026,ace2026}. Others retrieve whole trajectories as in-context examples~\citep{expel2024}. A third group compiles traces into executable tools that later runs call directly~\citep{cai2023toolmakers,craft2024,inducingprogrammaticskills2025,skilldisco2026,demystifyingskills2026}. Whether prose is enough, or executable artifacts are needed, remains disputed, because the systems differ at once in what they store, how they verify it, and how they present it to the model. A reported gain in aggregate task success therefore does not show which choice produced it.

\begin{figure}[t]
  \centering
  \includegraphics[width=0.99\textwidth]{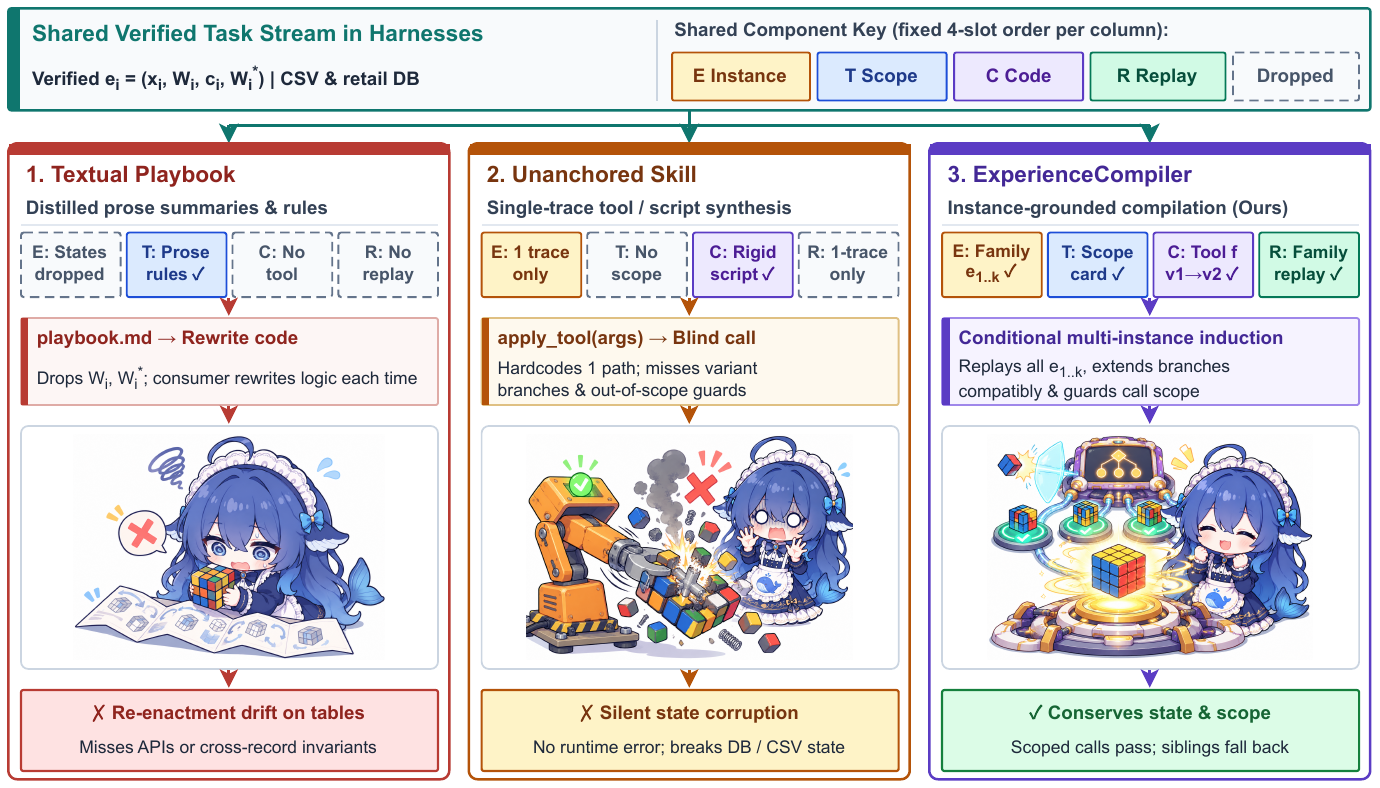}
  \caption{Experience reuse for stateful agents. Textual playbooks (left) keep prose without workspace states. Single-trace skills (center) keep one source trace, so variants can corrupt state undetected. \system (right) keeps compiled tools linked to all verified instances behind them.}
  \label{fig:harness_reuse}
\end{figure}

A further weakness lies in how an artifact relates to the executions behind it. A rule is distilled from several traces, or a tool is accepted after checking against the one trace it came from, and the link to the remaining episodes is then discarded (\Cref{fig:harness_reuse}). Three problems follow. Revising a tool as new tasks arrive cannot be checked against the episodes it was built from, so earlier coverage can regress unnoticed. What consolidating related episodes into one parameterized tool adds over reusing their raw code is not measured. A call that falls outside the tool's source episodes often fails without raising an exception, and nothing marks the call as out of scope.

We address these problems with \system, which makes the link between an artifact and its executions part of the library. Its unit is the verified \emph{experience instance}: a solved request together with its initial workspace, its executable trace, and the final state accepted by the task evaluator (\Cref{sec:method}). Related instances form a \emph{cluster}, which is compiled into a parameterized tool that keeps links to every instance in the cluster. For example, three calendar tasks that check different preconditions before scheduling an event compile into one procedure linked to all three runs.

The links serve two purposes. First, they let one set of verified runs, produced by the model that builds the library, be shown to the model that uses it as text (\ectext), code (\ecinst), compiled tools (\ecart), or compiled tools with their instances (\ecfull), so the forms can be compared on equal evidence. Second, they support the tool lifecycle: regression verification against every instance behind a tool, revision that keeps earlier calls valid, and applicability conditions derived from the stored instances. We evaluate on WorkBench Revisited~\citep{workbench2024,workbenchrevisited2026} and $\tau^2$-bench retail~\citep{barres2025tau2}, separating self-transfer (the same model builds and uses the library) from strong-to-weak transfer (a weaker model uses it).

A library kept this way can be audited, revised without losing coverage, and queried for the limits of each tool, which matters wherever agent actions change state that cannot easily be undone. Our contributions are:
\begin{itemize}[leftmargin=1.5em, itemsep=2pt, topsep=3pt]
  \item \textbf{Method.} We introduce \system, an experience library in which every compiled tool stays linked to the verified executions behind it. Those links support cluster-wide regression verification with backward-compatible revision, and applicability conditions derived directly from covered instances (\Cref{sec:method}).
  \item \textbf{Representation and compilation findings.} Comparing four exposure forms on identical verified instances shows that executable code, rather than prose, carries the cross-model gain (+52.2 and +63.8 points over text on WorkBench Revisited), and compilation matches raw-code accuracy with 38.5\% to 72.5\% fewer completion tokens (\Cref{sec:exposure,sec:consolidation}).
  \item \textbf{Empirical results.} Across revisions, \system reproduces all linked instances in both libraries (47 of 47 and 29 of 29), where matched-budget recompilation reproduces 30 and 12. On WorkBench Revisited, instance-derived applicability conditions bring \system to 84.9\% and 81.3\% on Qwen3-480B and Qwen2.5-72B, 9.8 and 9.7 points above the strongest of 11 external baselines (ASI), and cut mismatched first calls on Qwen2.5-72B from 13\% to 6.4\%. On $\tau^2$-bench retail with DeepSeek-V4-Flash, \system raises database success to 78.3\%, 22.5 points above 11-tool Zero-Shot; with Qwen2.5-72B the gain is not significant (\Cref{sec:consolidation,sec:failure,sec:applicability}).
\end{itemize}

\section{Related Work}
\label{sec:related}

\begin{figure*}[t]
  \centering
  \includegraphics[width=0.92\textwidth]{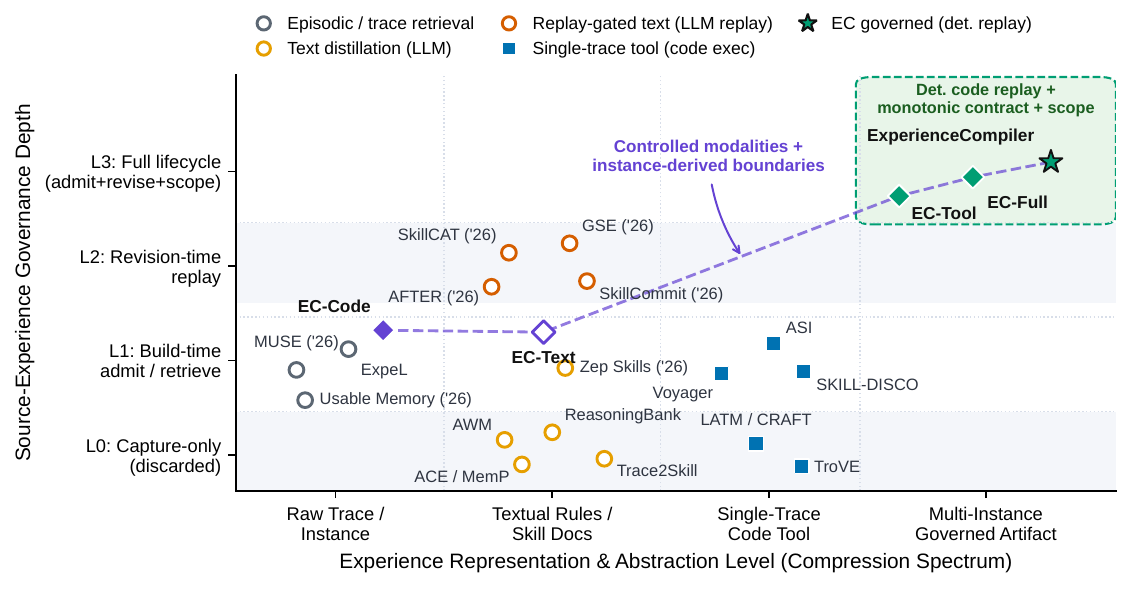}
  \caption{Positioning of \system among experience-reuse methods by representation level (horizontal) and by how far verified source experience constrains later use (vertical). Placement follows each method's published design, not a measured score.}
  \label{fig:lifecycle}
\end{figure*}

\paragraph{Textual experience}
Agents can reuse past work across episodes without weight updates by storing it as text~\citep{park2023generative,memgpt2023}. Reflexion~\citep{reflexion2023} kept self-critiques of failed attempts, while ExpeL~\citep{expel2024} gathered trajectories by self-play, maintained a rule set through add, edit, remove, and agree operations, and retrieved past trajectories. AWM~\citep{agentworkflowmemory2024} induced workflows from solved examples, ReasoningBank~\citep{reasoningbank2026} distilled strategies from successes and failures, Trace2Skill~\citep{trace2skill2026} merged lessons from parallel trajectories into skill documents, and ACE~\citep{ace2026} maintained an evolving playbook of context-level strategies.

As a non-distilled reference point, \emph{Precedent-Text} retrieves the raw task descriptions of previously solved episodes without executable code. These textual stores are inexpensive to build, but they do not provide an executable solution: the consumer still writes the program or action sequence, so faithful execution depends on the consumer model.

\paragraph{Executable experience}
Agents can act through tool calls~\citep{toolformer2023,kim2024llmcompiler} or by writing code~\citep{wang2024codeact}, which allows a past solution to be packaged as a callable function. Voyager~\citep{voyager2023} accumulated skills during open-ended exploration, LATM~\citep{cai2023toolmakers} used a strong model to write and test tools for a weaker model, CRAFT~\citep{craft2024} abstracted per-problem solutions into toolsets, and TroVE~\citep{trove2024} maintained a toolbox for math, table, and image questions.

In more recent work, ASI~\citep{inducingprogrammaticskills2025} and SkillWeaver~\citep{skillweaver2025} induced skills from agent trajectories, verifying each skill on its source trajectory or refining it through practice. SKILL-DISCO~\citep{skilldisco2026} distilled reusable structure from successful traces into executable skills, and Assay~\citep{assay2026} attributed outcomes to individual skills and suppressed harmful ones. \citet{hajimiri2026budget} further found that skill and memory modules do not always justify their token cost.

A single check against the source trace is common before an item is accepted, but methods differ in whether verified evidence continues to constrain the library after publication (\Cref{fig:lifecycle}). Recent analyses placed episodic traces, procedural skills, and declarative rules on one compression spectrum and noted that prior evaluations compared methods within a single representation level, leaving the effect of representation confounded with the method~\citep{ecs2026}. Studies that varied memory scale reported that the usability of uncurated memory degraded as stored traces accumulated~\citep{usablememory2026}.

Several concurrent works on skill evolution and procedural memory reuse source traces for building, replaying, or refining skills, including SkillCommit~\citep{skillcommit2026}, SkillCAT~\citep{skillcat2026}, GSE~\citep{gse2026}, MemP~\citep{memp2025}, and trace-compiled skill registries~\citep{zepskills2026}; AFTER benchmarks how procedural skills transfer across tasks, roles, and models~\citep{after2026}. \system instead links each executable Python procedure to the complete state-transition instances behind it. These links support deterministic regression verification over the cluster, signature checks that keep revisions backward compatible, four exposure forms derived from paired producer runs, and applicability conditions derived from covered episodes.

\paragraph{Governing and revising reusable skills}
Several studies found that accumulating skills or harness edits without validation could lower reliability~\citep{demystifyingskills2026,harnessupdate2026}. RBC~\citep{rbc2026} curated self-written playbooks through randomized experiments to remove harmful lessons, and BASM~\citep{basm2026} attached applicability cues and avoidance notes to tool-use memories.

Harness and prompt optimizers~\citep{gepa2025,alphaevolve2025,dgm2025,autoharness2026,metaharness2026,evoharness2026}, skill-refinement methods~\citep{skillpro2026,hasp2026,skillopt2026,skillcommit2026,skillrise2026,museautoskill2026,agentfactory2026}, and knowledge-base self-improvement~\citep{ksi2026} revised prompts, policies, or code over time and were usually evaluated by aggregate benchmark score. \system pursues the same goal of controlled reuse, but checks every revision on the tasks the artifact already covers, as in regression testing, while allowing only compatibility-constrained signature changes.

\paragraph{Producer-consumer transfer}
Building a library with a strong model and deploying it on a cheaper one is an alternative to weight distillation that separates construction from use~\citep{cai2023toolmakers}. Related work built agents, harnesses, or skill sets with one model and evaluated the result afterwards~\citep{hyperagents2026,ahe2026,skilllearnbench2026,skillsandbox2026}. Comparing same-model self-transfer with strong-to-weak transfer lets us observe invocation errors that a stronger producer avoids by falling back to its own code.

\section{ExperienceCompiler}
\label{sec:method}

This section describes the setting and the experience instances that the library stores (\Cref{sec:setting,sec:instances}), then clustering with regression verification (\Cref{sec:admission}), compatibility-constrained revision (\Cref{sec:evolution}), and applicability conditions derived from the instances (\Cref{sec:boundary}). One calendar-scheduling cluster (\Cref{fig:case}) serves as the running example.

\subsection{Problem Setting}
\label{sec:setting}

An agent processes stateful tasks in batches. The model that builds the library is the \emph{producer}, and the model that later uses it is the \emph{consumer}. Each task gives an instruction and a resettable initial workspace, and a task evaluator accepts or rejects the final workspace. Within a batch, all episodes read the same frozen library, and updates are published only between batches. Learning, development, and test tasks are disjoint, and the library stays frozen at test time.

\begin{figure*}[t]
  \centering
  \includegraphics[width=0.95\textwidth]{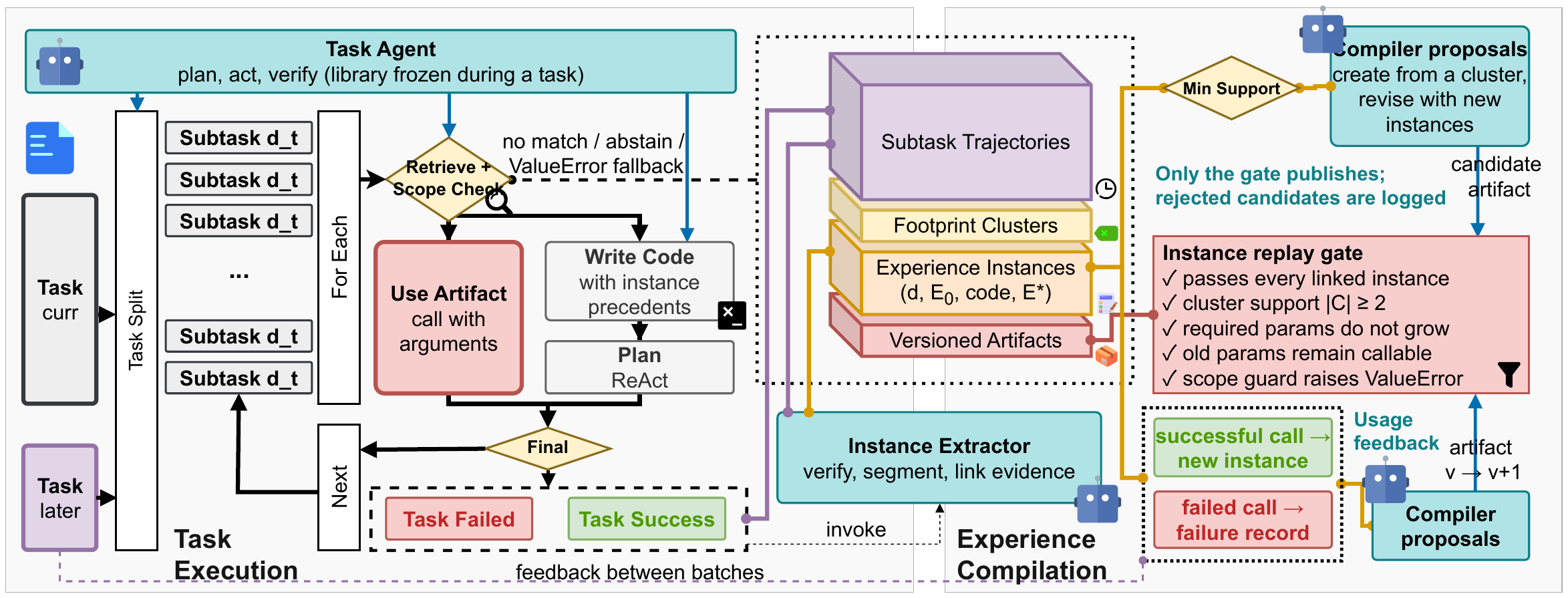}
  \caption{\system links every verified instance to the procedures compiled from it. \textbf{Left}: call-time use of the frozen library. \textbf{Middle}: accepted trajectories stored as instances and grouped into clusters. \textbf{Right}: compilation and revision, published only after replaying every linked instance.}
  \label{fig:overview}
\end{figure*}

The library holds two linked collections: verified \emph{experience instances} and callable Python \emph{artifacts}. Each artifact is compiled from a \emph{cluster} of related instances and keeps links to all of them (\Cref{fig:overview}). These links support verification, revision, and applicability checks.

\subsection{Verified Experience Instances and Exposure Forms}
\label{sec:instances}

An experience instance stores a solved request with four parts: the instruction, the initial workspace, the executed trace, and the final workspace accepted by the evaluator. It enters the library only after acceptance on the first attempt or after one error-guided repair, and failed trajectories are logged but never compiled. The trace is a Python script over CSV tables on WorkBench Revisited and the sequence of database reads and writes in a dialogue on retail.

A library that keeps only distilled procedures loses the workspace states against which they could be replayed. Keeping the initial and final states makes every compilation, revision, and applicability check replayable, and lets the four exposure forms \ectext{}, \ecinst{}, \ecart{}, and \ecfull{} be derived from paired producer runs (\Cref{sec:baselines}).

\subsection{Instance Clustering and Regression Verification}
\label{sec:admission}

The compiler groups instances by the similarity of their instruction wording and of the workspace API calls in their traces. The similarity score $s$ is the mean of two Jaccard overlaps, shared tokens over all tokens in the instructions and shared calls over all calls in the traces. It is zero when both tasks write to the workspace but through different sets of write calls, so tasks with conflicting writes are never merged. On retail, instances are grouped by write-action category (\Cref{sec:app_tau2_alg}). In the running example, three first-batch calendar tasks check different preconditions before creating an event, but share write calls and wording and form one cluster.

Grouping is greedy. The instance with the most neighbors at $s \ge 0.35$ seeds a cluster with its three nearest neighbors at most, and this repeats until no candidate pair remains (\Cref{alg:learn}). The compiler turns a cluster into a callable procedure, a statement of when it applies, and, for each instance, the arguments that reproduce it (\Cref{sec:app_algorithms}).

A candidate artifact is published only if it passes signature, distinct-instance, and test-disjointness checks and replays every instance in its cluster. Each replay runs the artifact with the instance's stored arguments on a fresh copy of the initial workspace in an isolated sandbox. It must finish without error and produce the accepted final workspace under the benchmark comparator (\Cref{sec:app_admit}). Rejected candidates are logged.

\subsection{Compatibility-Constrained Revision Across Batches}
\label{sec:evolution}

Between batches, newly solved instances that existing artifacts do not cover are routed to a revision target. If the producer called an artifact, the call failed, and the producer then solved the task directly, the instance goes to that artifact. Otherwise it goes to the artifact with the most similar linked instances, provided the score reaches the clustering threshold (\Cref{sec:app_learn}). The compiler reads the current version and the new instances and proposes the next version.

\begin{figure*}[t]
  \centering
  \includegraphics[width=0.99\textwidth]{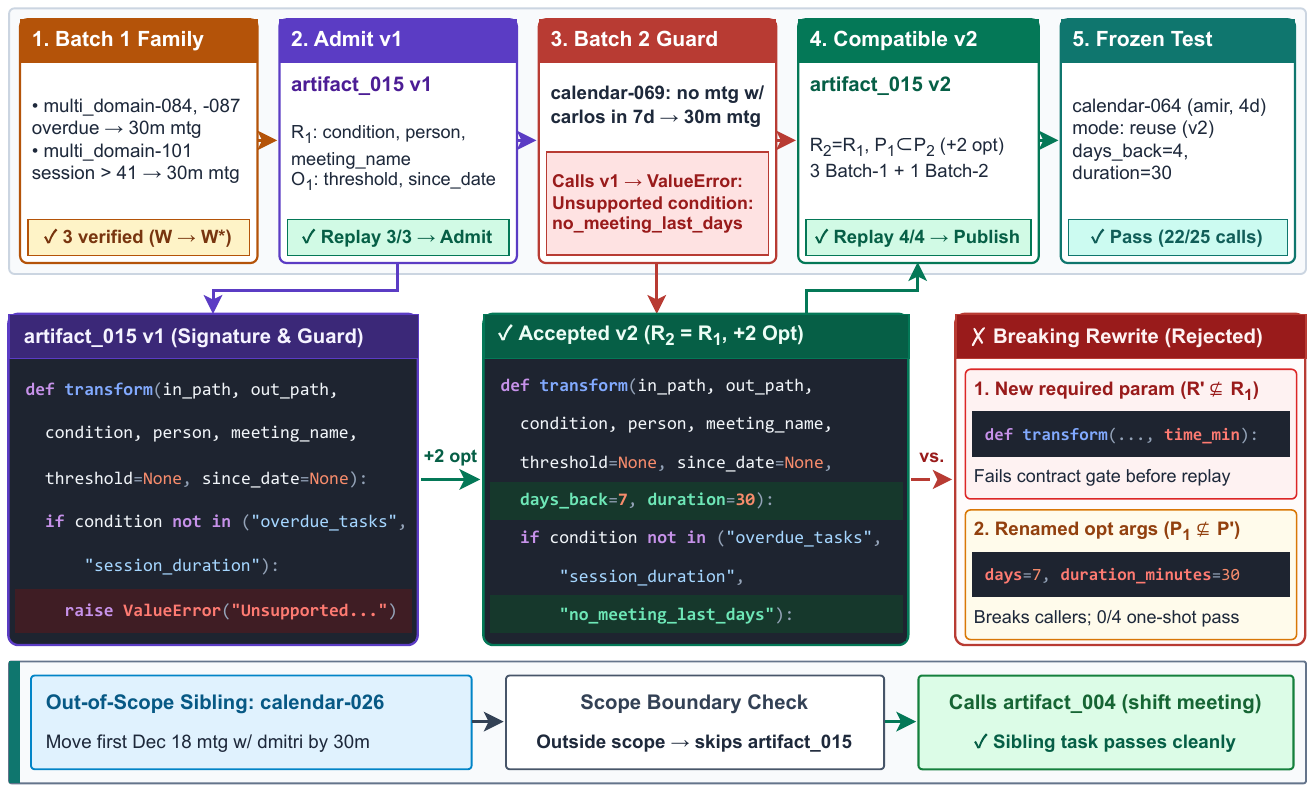}
  \caption{Revision of one cluster (\texttt{artifact\_015}) across three batches in the GLM-5.3 library, and a contract-breaking rewrite that is rejected.}
  \label{fig:case}
\end{figure*}

A revision is published only if it keeps earlier calls valid. Writing $R_v$ for the required parameters and $P_v$ for all parameters of version $v$, the contract enforces \Cref{eq:monotonic}:
\begin{equation}
R_{v+1} \subseteq R_v, \qquad P_v \subseteq P_{v+1},
\label{eq:monotonic}
\end{equation}
so required parameters may gain defaults but no new required parameter appears and no name is dropped. The revision must also replay every linked instance, old ones under their stored arguments and new ones under theirs. In the running example, $v_1$ is published after replaying three linked instances. A second-batch task then needs a meeting-gap precondition that $v_1$ rejects, and the accepted $v_2$ adds two optional parameters and replays all four instances (\Cref{fig:case}).

\subsection{Instance-Derived Applicability Conditions}
\label{sec:boundary}

Passing historical replay does not show that a future request lies inside an artifact's scope. At invocation, the runtime checks only that the artifact exists and its argument types are valid, so the consumer must decide whether the procedure fits. Three mechanisms built from the stored instances support that decision.

\paragraph{Artifact-level applicability cues}
During compilation, the compiler exposes one parameter per independent choice, rejects unsupported inputs with an argument error, and writes an applicability statement grounded in the linked instructions. In \ecfull{}, retrieved artifacts include their linked instances, which show the consumer concrete calls next to the function body.

\paragraph{Nearest-neighbor evidence-membership routing}
On WorkBench Revisited, the consumer either calls a compiled artifact or writes Python from retrieved code examples, so applicability reduces to whether the request resembles an episode behind the candidate tool. The runtime finds the verified learning instance whose instruction is closest to the query by Jaccard overlap. If that instance belongs to the top-ranked artifact's cluster, the query takes the compiled \ecfull{} path. Otherwise another cluster or an uncompiled episode is closer than every instance behind the artifact, and the runtime routes to \ecinst{} (\Cref{sec:app_algorithms}).

\paragraph{Runtime guards for multi-turn tool calling}
On retail, compiled artifacts sit beside primitive database tools, and the opening user turn is too brief for lexical routing. \system instead pairs contrastive applicability notes with two runtime guards inferred from each artifact's linked instances, and checks before deployment that both leave every linked learning call unaffected. The order-status guard blocks calls on orders whose live status never appeared in the linked instances, such as an exchange on a pending order. The key-domain guard blocks arguments whose key entity type never appeared there. A blocked call returns a guard message, and the agent can fall back to primitive tools in the same dialogue (\Cref{sec:app_algorithms}).

\section{Experimental Setup}
\label{sec:setup}

We evaluate \system in two stateful environments, each separating same-model self-transfer from strong-to-weak cross-model transfer under matched splits and execution budgets.

\subsection{Benchmarks and Protocol}
\label{sec:benchmarks}

\paragraph{WorkBench Revisited}
WorkBench Revisited~\citep{workbench2024,workbenchrevisited2026} evaluates single-turn Python synthesis over five office CSV tables. Its 69 task templates are split within each template into learning, development, test, and reserve instantiations, which gives 276 test tasks, each run over three seeds for 828 trials per arm. A trial allows two attempts in an isolated sandbox and passes only if the final workspace exactly matches the gold state. We test self-transfer with DeepSeek-V4-Flash and strong-to-weak transfer from GLM-5.3-Flash (GLM-5.3) to Qwen3-Coder-480B (Qwen3-480B) and Qwen2.5-72B.

\paragraph{$\tau^2$-bench retail}
$\tau^2$-bench retail~\citep{barres2025tau2} evaluates multi-turn customer-service dialogues against a simulated user over a JSON retail database. To test whether compiled procedures can reconstruct coupled multi-table writes from low-level primitives, we build a reduced toolset, \texttt{RetailPrimTools}, that replaces the seven stock composite write tools with two generic primitives, \texttt{db\_get} and \texttt{db\_set}, and keeps nine read, calculator, and transfer helpers (\Cref{sec:app_tau2_alg}). The 16-tool stock set serves as a zero-shot reference.

The 114 retail tasks span seven single-write categories, \texttt{read\_only}, and a composite \texttt{multi} category that requires several writes. They are stratified into 62 learning, 12 development, and 40 test tasks, run over three seeds for 120 trials per arm. Learning clusters trajectories using only visible dialogue and database diffs, without gold actions. At test time, instance retrieval starts after the first customer utterance is visible, which we call \emph{turn-1 visible} retrieval.

\paragraph{Protocol and statistical reporting}
In every track, the producer processes the learning split in three batches and freezes the library and retrieval statistics before evaluation. Development tasks are used only for harness verification, and test feedback never revises artifacts or prompts. Neither applicability condition uses tuned cutoffs. WorkBench Revisited routing depends on the frozen learning store and the query, and retail guards depend on the frozen store and live database state. Because routing is deterministic given the frozen store, we evaluate \system post hoc by selecting, per task and seed, between the logged \ecfull{} and \ecinst{} branches, and we charge the spend of the selected branch (\Cref{tab:app_lifecycle}).

Every scheduled task-seed pair is scored as executed. We report unadjusted 95\% confidence intervals from 10,000 task-clustered bootstrap resamples. \Cref{sec:app_tau2_setup} reports sensitivity to an upstream reference-action exception on retail task 64, and \Cref{tab:app_orders} measures build-order variance across three arrival orders per producer.

\subsection{Baselines, Controlled Modalities, and Ablations}
\label{sec:baselines}

\paragraph{External baselines}
On WorkBench Revisited, we compare against 11 external baselines under the same learning split, prompt frame, sandbox, and attempt budget (\Cref{sec:app_baselines}). Seven are textual: Precedent-Text, AWM, ReasoningBank, Trace2Skill, ExpeL-Insights, ExpeL, and a frozen build-only ACE variant. Four are executable: LATM, CRAFT, ASI, and SKILL-DISCO. Published executable baselines target single-turn file synthesis, so external comparisons run only on WorkBench Revisited, and retail holds the producer library fixed across exposure forms.

\paragraph{Controlled modalities and complete method}
\Cref{tab:main} compares four controlled exposure forms built from paired producer runs. Running the producer without compilation yields an instance-only store, from which \ectext{} and \ecinst{} expose the same retrieved instances as prose summaries or verified code. \ecart{} and \ecfull{} expose compiled procedures from the compiled store, without and with linked instances. \system adds nearest-neighbor evidence-membership routing between \ecfull{} and \ecinst{}. A diagnostic row, Code (shared), reads the top three code examples from the compiled store without mounting tools, which isolates learning-time writebacks. On retail (\Cref{tab:tau2_main}), 11-tool Zero-Shot, \ecinst{}, \ecart{}, \ecfull{}, and \system share one frozen producer library.

\paragraph{Component ablations}
\Cref{tab:ablation} removes components relative to \ecfull{} on WorkBench Revisited, in three groups. For verification and revision, we freeze revision at $v_1$ and remove a verification bundle of regression verification, revision, compiler guard prompts, and the check prompt, with or without linked instances. For applicability cues, we drop linked instances, inline source, the check prompt, or compiler guard prompts, singly and together. For learning signals, we drop failure routing or usage feedback.

\subsection{Metrics}
\label{sec:metrics}

On WorkBench Revisited, success rate ($\mathrm{SR}$) is exact workspace-match accuracy within two attempts. $\mathrm{LowT}$ counts the templates, out of 69, with mean success below one third, and $\mathrm{OutTok}$ is mean consumer completion tokens per trial. A \emph{reuse event} is the top-ranked retrieved item for retrieval methods or the first artifact call for executable methods. It is \emph{matched} if the test template appears among its source learning templates and \emph{mismatched} otherwise. $\mathrm{Mis.}$ is the mismatched share, and $\mathrm{SR_M}$ and $\mathrm{SR_m}$ are success rates on matched and mismatched events (\Cref{sec:app_metrics}). A \emph{wrong-state} trial finishes without a runtime exception or contract refusal but fails state verification.

On retail, \dbsr{} checks semantic database equivalence with the gold post-task state (\Cref{sec:app_tau2_setup}). Write-covered accuracy ($\mathrm{WC}$) is success on the 20 single-write test tasks that the published libraries cover. Strict DB+NL also requires the natural-language assertions to pass. A \emph{false success claim} is a failed database trial whose final assistant reply claims success. Dollar costs sum API charges on WorkBench Revisited and list-rate token charges across agent, user-simulator, and judge calls on retail (\Cref{sec:app_pricing}).

\section{Results}
\label{sec:results}

\subsection{Exposure Form and Transfer Regime}
\label{sec:exposure}

Executable code accounted for most of the accuracy gain from reuse (\Cref{tab:main}). Under strong-to-weak transfer from GLM-5.3, \ecinst{} exceeded \ectext{} on the same retrieved instances by 52.2 points on Qwen3-480B and 63.8 points on Qwen2.5-72B, and it exceeded all 11 external baselines on both cross-model consumers. Textual methods summarize episodes in prose without workspace APIs or table schemas, so a weaker consumer must reconstruct the script itself.

Self-transfer gains were smaller than cross-model gains. DeepSeek-V4-Flash reusing its own solutions with \ecinst{} gained 34.3 points over Zero-Shot and reached 70.0\%, close to CRAFT at 72.1\%. Transfer from GLM-5.3 raised Qwen3-480B by 57.5 points and Qwen2.5-72B by 69.0 points, because verified traces supplied exact domain-API usage that weaker consumers rarely synthesized alone. Replacing instance-only code with the top three examples from the compiled store (Code, shared) added 0.8 to 4.2 points.

\begin{table}[t]
  \centering
  \footnotesize
  \caption{Exposure form and routing on WorkBench Revisited (828 trials per arm). \ectext{} and \ecinst{} read the instance-only store, \ecart{} and \ecfull{} the compiled library, and \system selects per task and seed between logged \ecfull{} and \ecinst{} branches (\Cref{sec:boundary}). \emph{Code, shared (diagnostic)} reads the top three code examples from the compiled store without tools and is excluded from top-three shading. $\Delta_{\mathrm{EC}}$ is \system minus each method, and $^{*}$ marks unadjusted 95\% task-paired bootstrap intervals excluding zero. $\mathrm{LowT}$ counts the 69 templates with success below one third.}
  \label{tab:main}
  \setlength{\tabcolsep}{2.2pt}
  \begin{tabular}{@{}l*{3}{cccc}@{}}
    \toprule
    & \multicolumn{4}{c}{\textbf{DeepSeek-V4-Flash}} & \multicolumn{4}{c}{\textbf{GLM-5.3 $\to$ Qwen3-480B}} & \multicolumn{4}{c}{\textbf{GLM-5.3 $\to$ Qwen2.5-72B}} \\
    \cmidrule(lr){2-5} \cmidrule(lr){6-9} \cmidrule(lr){10-13}
    \textbf{Method} & \textbf{SR}$\uparrow$ & $\boldsymbol{\Delta_{\mathrm{EC}}}$ & \textbf{LowT}$\downarrow$ & \textbf{OutTok}$\downarrow$ & \textbf{SR}$\uparrow$ & $\boldsymbol{\Delta_{\mathrm{EC}}}$ & \textbf{LowT}$\downarrow$ & \textbf{OutTok}$\downarrow$ & \textbf{SR}$\uparrow$ & $\boldsymbol{\Delta_{\mathrm{EC}}}$ & \textbf{LowT}$\downarrow$ & \textbf{OutTok}$\downarrow$ \\
    \midrule
    \multicolumn{13}{@{}l}{\textit{No experience}} \\
    Zero-Shot & 35.7 & $+36.0^{*}$ & 38 & 893 & 22.9 & $+62.0^{*}$ & 45 & 654 & 9.1 & $+72.2^{*}$ & 60 & 559 \\
    \midrule
    \multicolumn{13}{@{}l}{\textit{Textual experience}} \\
    Precedent-Text & 35.7 & $+36.0^{*}$ & 34 & 780 & 25.6 & $+59.3^{*}$ & 45 & 685 & 9.3 & $+72.0^{*}$ & 61 & 615 \\
    AWM & 43.5 & $+28.3^{*}$ & 31 & 639 & 45.8 & $+39.1^{*}$ & 23 & 660 & 11.7 & $+69.6^{*}$ & 60 & 745 \\
    ReasoningBank & 39.1 & $+32.6^{*}$ & 33 & 698 & 29.7 & $+55.2^{*}$ & 39 & 716 & 8.8 & $+72.5^{*}$ & 61 & 723 \\
    Trace2Skill & 57.1 & $+14.6^{*}$ & 17 & 1013 & 26.6 & $+58.3^{*}$ & 40 & 545 & 19.3 & $+62.0^{*}$ & 49 & 733 \\
    ExpeL-Insights & 65.5 & $+6.3^{*}$ & 17 & 551 & 34.2 & $+50.7^{*}$ & 33 & 705 & 10.5 & $+70.8^{*}$ & 63 & 698 \\
    ExpeL & 60.4 & $+11.4^{*}$ & 21 & 599 & 52.9 & $+32.0^{*}$ & 25 & 509 & 32.1 & $+49.2^{*}$ & 42 & 453 \\
    ACE (frozen) & 51.8 & $+19.9^{*}$ & 21 & 740 & 34.9 & $+50.0^{*}$ & 34 & 699 & 17.9 & $+63.4^{*}$ & 53 & 688 \\
    \midrule
    \multicolumn{13}{@{}l}{\textit{Executable experience}} \\
    LATM & 40.7 & $+31.0^{*}$ & 33 & 589 & 53.7 & $+31.2^{*}$ & 22 & 283 & 56.0 & $+25.2^{*}$ & 25 & 245 \\
    CRAFT & \shadeC\textbf{72.1} & $-0.4\phantom{^{*}}$ & \shadeC\textbf{14} & 570 & 68.4 & $+16.5^{*}$ & 13 & 462 & 54.2 & $+27.1^{*}$ & 21 & 534 \\
    ASI & 65.3 & $+6.4^{*}$ & 18 & \shadeC\textbf{272} & 75.1 & $+9.8^{*}$ & 12 & \shadeA 156 & 71.6 & $+9.7^{*}$ & 17 & \shadeC\textbf{96} \\
    SKILL-DISCO & 66.3 & $+5.4^{*}$ & 17 & 381 & 67.8 & $+17.1^{*}$ & 16 & 214 & 65.9 & $+15.3^{*}$ & 18 & 165 \\
    \midrule
    \multicolumn{13}{@{}l}{\textit{Ours: controlled exposure modalities and complete adaptive method}} \\
    \ectext & 36.5 & $+35.3^{*}$ & 33 & 718 & 28.3 & $+56.6^{*}$ & 42 & 669 & 14.4 & $+66.9^{*}$ & 56 & 580 \\
    \ecinst & 70.0 & $+1.7\phantom{^{*}}$ & 19 & 537 & \shadeB\second{80.4} & $+4.5^{*}$ & \shadeA 8 & 402 & \shadeA 78.1 & $+3.1\phantom{^{*}}$ & \shadeC\textbf{9} & 422 \\
    \ecart & 66.4 & $+5.3^{*}$ & \shadeC\textbf{14} & \shadeA 349 & 78.7 & $+6.2^{*}$ & \shadeB\second{7} & \shadeC\textbf{139} & 72.9 & $+8.3^{*}$ & 13 & \shadeA 132 \\
    \ecfull & \shadeA 71.6 & $+0.1\phantom{^{*}}$ & \shadeC\textbf{14} & \shadeB\second{330} & \shadeA 80.3 & $+4.6^{*}$ & 10 & \shadeB\second{142} & \shadeB\second{78.3} & $+3.0\phantom{^{*}}$ & \shadeA 10 & \shadeB\second{116} \\
    \textit{Code, shared (diagnostic)} & 74.2 & $-2.4\phantom{^{*}}$ & 13 & 483 & 81.2 & $+3.7^{*}$ & 8 & 439 & 82.1 & $-0.8\phantom{^{*}}$ & 8 & 439 \\
    \rowcolor{green!10}\textbf{\ecours} & \shadeB\second{71.7} & -- & 16 & 404 & \shadeC\textbf{84.9} & -- & \shadeC\textbf{6} & 232 & \shadeC\textbf{81.3} & -- & \shadeC\textbf{9} & 230 \\
    \bottomrule
  \end{tabular}
\end{table}

\begin{figure}[tb]
  \centering
  \includegraphics[width=\textwidth]{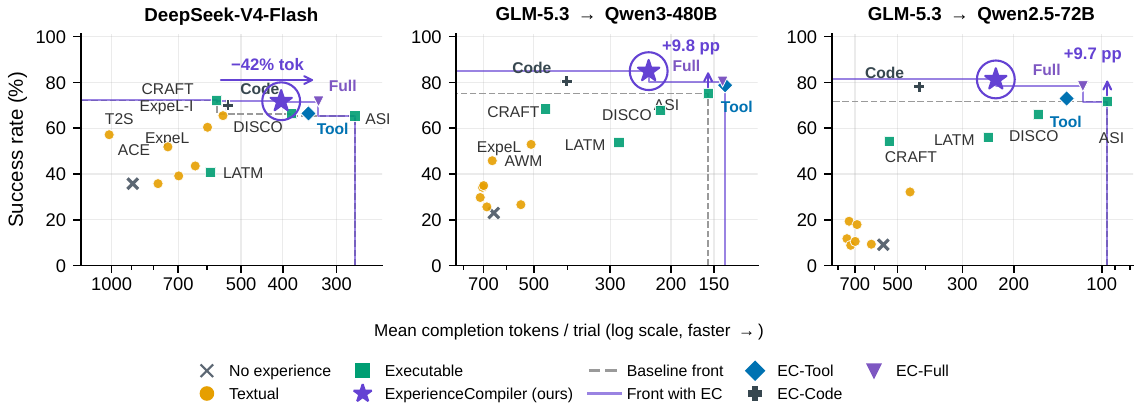}
  \caption{Accuracy against mean completion tokens per trial on WorkBench Revisited (828 trials per point). Up and right is better; the token axis is log-scaled and reversed.}
  \label{fig:methods_pareto}
\end{figure}

On retail (\Cref{tab:tau2_main}), removing the seven stock composite write tools lowered DeepSeek-V4-Flash Zero-Shot accuracy to 55.8\%, 35 points below the 16-tool reference, and Qwen2.5-72B reached only 26.7\%. Under transfer to Qwen2.5-72B, \ecinst{} with turn-1 visible retrieval raised \dbsr{} to 35.0\%, 8.3 points above Zero-Shot, mainly on composite \texttt{multi} dialogues, where full producer trajectories showed user confirmation and call ordering (\Cref{tab:app_tau2_family}).

\begin{table}[t]
  \centering
  \small
  \caption{Results on $\tau^2$-bench retail (120 trials per arm: 40 tasks $\times$ 3 seeds). $\mathrm{WC}$ is success on the 20 single-write test tasks, and \emph{False claims} counts failed database trials whose final reply claims success. $\Delta_{\mathrm{Z}}$ is measured against the consumer's 11-tool Zero-Shot arm ($^{*}$: unadjusted 95\% paired interval excludes zero). Stock 16-tool Zero-Shot is a different-toolset reference. Bold is the best value per column among 11-tool arms. Producer GLM-5.3 reaches 69.2\% \dbsr{} under 11-tool Zero-Shot. Extended metrics are in \Cref{tab:app_tau2_ci}.}
  \label{tab:tau2_main}
  \setlength{\tabcolsep}{3.5pt}
  \begin{tabular}{@{}l*{2}{cccc}@{}}
    \toprule
    & \multicolumn{4}{c}{\textbf{DeepSeek-V4-Flash (self-transfer)}} & \multicolumn{4}{c}{\textbf{GLM-5.3 $\to$ Qwen2.5-72B}} \\
    \cmidrule(lr){2-5} \cmidrule(lr){6-9}
    \textbf{Condition} & \textbf{DB-SR}$\uparrow$ & $\boldsymbol{\Delta_{\mathrm{Z}}}$ & \textbf{WC}$\uparrow$ & \textbf{False claims}$\downarrow$ & \textbf{DB-SR}$\uparrow$ & $\boldsymbol{\Delta_{\mathrm{Z}}}$ & \textbf{WC}$\uparrow$ & \textbf{False claims}$\downarrow$ \\
    \midrule
    Zero-Shot (Stock 16 tools) & 90.8 & $+35.0^{*}$ & 85.0 & 8 & -- & -- & -- & -- \\
    \midrule
    Zero-Shot (11 primitive tools) & 55.8 & -- & 60.0 & 45 & 26.7 & -- & 36.7 & \textbf{64} \\
    \ecinst{} (turn-1 visible) & 62.5 & $+6.7\phantom{^{*}}$ & 68.3 & 39 & \textbf{35.0} & $+8.3^{*}$ & 40.0 & \textbf{64} \\
    \ecart & 70.8 & $+15.0^{*}$ & \textbf{73.3} & 30 & 23.3 & $-3.3\phantom{^{*}}$ & 33.3 & 73 \\
    \ecfull & 68.3 & $+12.5^{*}$ & \textbf{73.3} & 32 & 25.8 & $-0.8\phantom{^{*}}$ & 36.7 & 75 \\
    \rowcolor{green!10}\textbf{\ecours} & \textbf{78.3} & $\mathbf{+22.5^{*}}$ & \textbf{73.3} & \textbf{20} & 34.2 & $+7.5\phantom{^{*}}$ & \textbf{46.7} & 65 \\
    \bottomrule
  \end{tabular}
\end{table}

\subsection{Consolidation and Cross-Batch Maintenance}
\label{sec:consolidation}

Raw code already gave a strong accuracy base, so compilation is judged by generation cost and maintenance (\Cref{fig:methods_pareto,tab:main}). \ecfull{} matched \ecinst{} accuracy on all three consumers while cutting mean completion tokens by 38.5\%, 64.8\%, and 72.5\% on DeepSeek-V4-Flash, Qwen3-480B, and Qwen2.5-72B. On DeepSeek-V4-Flash, \ecfull{} was within 0.5 points of CRAFT with 42\% fewer completion tokens, and \system was within 0.4 points with 29\% fewer. Dollar spend stayed above \ecinst{} on all three consumers (\Cref{tab:app_lifecycle}).

On retail, compilation also raised accuracy under self-transfer: DeepSeek-V4-Flash \dbsr{} rose from 62.5\% with \ecinst{} to 70.8\% with \ecart{} and 68.3\% with \ecfull{}, with no runtime errors in DeepSeek-V4-Flash artifact calls (\Cref{tab:app_tau2_calls}). On Qwen2.5-72B, unguarded single-cluster tools fell below \ecinst{} (23.3\% and 25.8\% versus 35.0\%), because the weaker caller invoked write procedures before it had the needed information.

\begin{figure*}[t]
  \centering
  \includegraphics[width=0.96\textwidth]{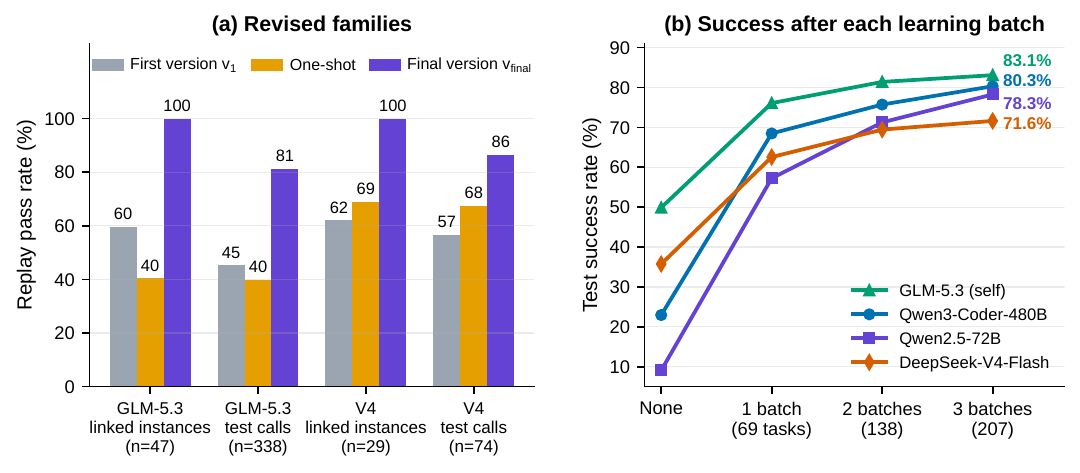}
  \caption{\textbf{(a)} Replay pass rates of revised GLM-5.3 clusters at $v_1$, one-shot, and final versions. \textbf{(b)} Test success after each learning batch.}
  \label{fig:evolution}
\end{figure*}

Linked instances turned revision across batches into a regression check (\Cref{tab:revision,fig:case,fig:evolution}). Incremental compatible revision reproduced every linked instance in the revised clusters, 47 of 47 under GLM-5.3 and 29 of 29 under DeepSeek-V4-Flash, whereas matched-budget one-shot recompilation from the same evidence passed 30 of 47 and 12 of 29. On retail, regression verification also rejected six defective candidates before publication, including mismapped item variants in \texttt{modify\_items} and an inverted gift-card refund sign in \texttt{cancel}.

\begin{table}[t]
  \centering
  \small
  \caption{Revision of linked clusters on WorkBench Revisited. \emph{All inst.} counts reproduced linked instances across revised clusters, \emph{Added} counts passes on post-$v_1$ instances, and \emph{All-pass clusters} counts clusters where every linked instance passes. \emph{Test pass} and \emph{Test SR} replay fixed recorded test calls under $v_1$, single-call one-shot, and $v_{\mathrm{final}}$. Dashes mark rows audited on training evidence only.}
  \label{tab:revision}
  \setlength{\tabcolsep}{7pt}
  \begin{tabular}{@{}lccccc@{}}
    \toprule
    \textbf{Version} & \textbf{All inst.} & \textbf{Added} & \textbf{All-pass clusters} & \textbf{Test pass} & \textbf{Test SR} \\
    \midrule
    \multicolumn{6}{@{}l}{\textit{GLM-5.3 library (9 of 29 clusters revised; 338 recorded test calls across 480B and 72B)}} \\
    First version ($v_1$) & 28 / 47 & 2 / 21 & 1 / 9 & 153 / 338 & 45.3\% \\
    One-shot (single call) & 19 / 47 & 3 / 21 & 2 / 9 & 135 / 338 & 39.9\% \\
    One-shot (matched budget) & 30 / 47 & 10 / 21 & 3 / 9 & -- & -- \\
    \rowcolor{green!10}\textbf{Incremental ($v_{\mathrm{final}}$)} & \textbf{47 / 47} & \textbf{21 / 21} & \textbf{9 / 9} & \textbf{275 / 338} & \textbf{81.4\%} \\
    \midrule
    \multicolumn{6}{@{}l}{\textit{DeepSeek-V4-Flash library (6 of 22 clusters revised; 74 recorded test calls on DeepSeek-V4-Flash)}} \\
    First version ($v_1$) & 18 / 29 & 3 / 14 & 0 / 6 & 42 / 74 & 56.8\% \\
    One-shot (single call) & 20 / 29 & 7 / 14 & 2 / 6 & 50 / 74 & 67.6\% \\
    One-shot (matched budget) & 12 / 29 & 3 / 14 & 0 / 6 & -- & -- \\
    \rowcolor{green!10}\textbf{Incremental ($v_{\mathrm{final}}$)} & \textbf{29 / 29} & \textbf{14 / 14} & \textbf{6 / 6} & \textbf{64 / 74} & \textbf{86.5\%} \\
    \bottomrule
  \end{tabular}
\end{table}

\subsection{Failures Without Exceptions}
\label{sec:failure}

\begin{figure}[t]
  \centering
  \includegraphics[width=0.95\textwidth]{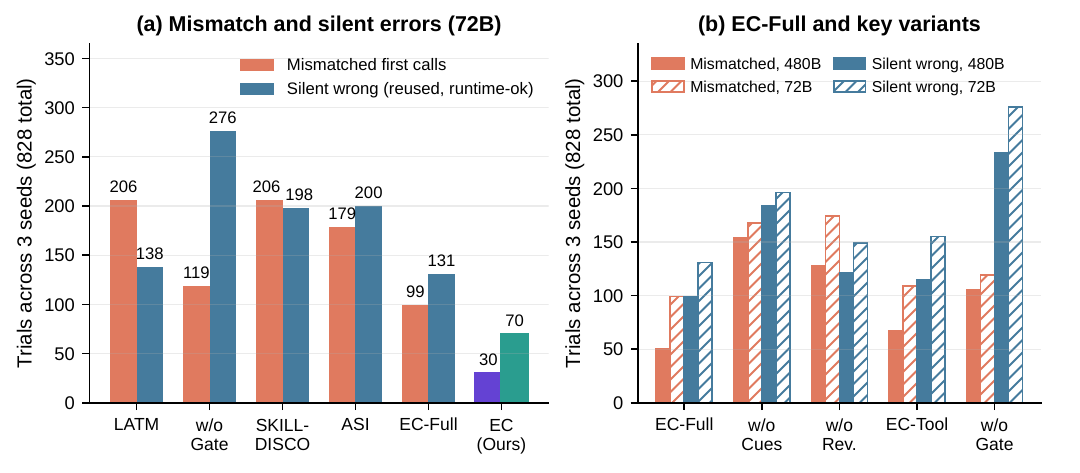}
  \caption{Mismatched first calls and wrong-state trials on WorkBench Revisited (828 trials per arm). \textbf{(a)}~Routing against \ecfull{} on Qwen2.5-72B. \textbf{(b)}~Component removals on Qwen3-480B (solid) and Qwen2.5-72B (hatched).}
  \label{fig:mismatch}
\end{figure}

Match status separated reuse outcomes (\Cref{tab:reuse,fig:mismatch}(a)). \ecfull{} succeeded on 87\% to 94\% of matched calls but on only 30\% to 41\% of mismatched calls. Its mismatched share of first calls was 7\% on Qwen3-480B and 13\% on Qwen2.5-72B, against 19\% and 22\% for ASI and 23\% and 29\% for SKILL-DISCO. Reweighting over event mix (\Cref{tab:app_decomp}) accounted for most of its margin over SKILL-DISCO and ASI on Qwen3-480B and 59\% of the ASI margin on Qwen2.5-72B, although \ecfull{} covered fewer templates than ASI on DeepSeek-V4-Flash (\Cref{tab:app_coverage}). Many failures were silent: on Qwen2.5-72B, 131 of 180 failed \ecfull{} trials finished without an exception, 81 from in-scope parameter-binding errors and 50 from out-of-scope calls, spread across 47 tasks.

\begin{table}[t]
  \centering
  \small
  \caption{Component ablation on WorkBench Revisited (828 trials per arm). The verification bundle removes regression verification, revision, compiler guard prompts, and the check prompt; the two bundle rows differ in whether linked instances are kept. Red marks drops whose 95\% paired interval against \ecfull{} excludes zero, darker for larger drops ($<5$, $5$ to $10$, $>10$~pp), and green marks gains. Dashes mark components inapplicable without clustering. Bold is the best rate per column.}
  \label{tab:ablation}
  \setlength{\tabcolsep}{3.0pt}
  \renewcommand{\arraystretch}{0.95}
  \begin{tabular}{@{}lccccccccc@{\hspace{10pt}}ccc@{}}
    \toprule
    & \multicolumn{2}{c}{\textbf{Verification}} & \multicolumn{5}{c}{\textbf{Call time}} & \multicolumn{2}{c}{\textbf{Learning}} & \multicolumn{3}{c}{\textbf{Success rate ($\uparrow$)}} \\
    \cmidrule(lr){2-3} \cmidrule(lr){4-8} \cmidrule(lr){9-10} \cmidrule(l){11-13}
    \textbf{Configuration} & \rotatebox{90}{Regression verif.} & \rotatebox{90}{Revision} & \rotatebox{90}{Linked inst.} & \rotatebox{90}{Statement} & \rotatebox{90}{Inline source} & \rotatebox{90}{Guard prompt} & \rotatebox{90}{Check prompt} & \rotatebox{90}{Failure routing} & \rotatebox{90}{Usage feedback} & \textbf{\shortstack{DeepSeek-\\V4-Flash}} & \textbf{480B} & \textbf{72B} \\
    \midrule
    \rowcolor{green!10}\textbf{\ecours{} (+ routing)} & \cmark & \cmark & \cmark & \cmark & \cmark & \cmark & \cmark & \cmark & \cmark & \textbf{71.7} & \shadeB\textbf{84.9} & \textbf{81.3} \\
    \ecfull{} (reference) & \cmark & \cmark & \cmark & \cmark & \cmark & \cmark & \cmark & \cmark & \cmark & 71.6 & 80.3 & 78.3 \\
    \midrule
    \multicolumn{13}{@{}l}{\textit{Applicability ablations (relative to \ecfull)}} \\
    \ecart{} (\emph{w/o} linked instances) & \cmark & \cmark & \xmark & \cmark & \cmark & \cmark & \cmark & \cmark & \cmark & \dropB 66.4 & 78.7 & \dropB 72.9 \\
    \emph{w/o} inline source & \cmark & \cmark & \cmark & \cmark & \xmark & \cmark & \cmark & \cmark & \cmark & 71.6 & 77.8 & 76.6 \\
    \emph{w/o} check prompt & \cmark & \cmark & \cmark & \cmark & \cmark & \cmark & \xmark & \cmark & \cmark & 70.9 & 81.0 & 77.8 \\
    \emph{w/o} compiler guard prompts & \cmark & \cmark & \cmark & \cmark & \cmark & \xmark & \xmark & \cmark & \cmark & 73.7 & 77.2 & 75.5 \\
    \emph{w/o} statements, source, and guard cues & \cmark & \cmark & \cmark & \xmark & \xmark & \xmark & \xmark & \cmark & \cmark & 74.3 & \dropC 69.6 & \dropC 67.6 \\
    \midrule
    \multicolumn{13}{@{}l}{\textit{Learning-side ablations (relative to \ecfull)}} \\
    \emph{w/o} revision (frozen at $v_1$) & \cmark & \xmark & \cmark & \cmark & \cmark & \cmark & \cmark & \cmark & \cmark & 72.8 & \dropB 75.2 & \dropB 73.2 \\
    \emph{w/o} failure routing & \cmark & \cmark & \cmark & \cmark & \cmark & \cmark & \cmark & \xmark & \cmark & \dropB 66.4 & 78.9 & 78.9 \\
    \emph{w/o} usage feedback & \cmark & \cmark & \cmark & \cmark & \cmark & \cmark & \cmark & \cmark & \xmark & 69.0 & 79.2 & 74.4 \\
    \midrule
    \multicolumn{13}{@{}l}{\textit{Combined removals}} \\
    \emph{w/o} revision and instances & \cmark & \xmark & \xmark & \cmark & \cmark & \cmark & \cmark & \cmark & \cmark & \dropB 63.0 & \dropC 69.4 & \dropC 66.7 \\
    \emph{w/o} failure routing and instances & \cmark & \cmark & \xmark & \cmark & \cmark & \cmark & \cmark & \xmark & \cmark & \dropB 62.0 & 77.4 & 73.6 \\
    \emph{w/o} usage feedback and instances & \cmark & \cmark & \xmark & \cmark & \cmark & \cmark & \cmark & \cmark & \xmark & \dropB 62.4 & \dropB 72.7 & \dropB 72.1 \\
    \emph{w/o} verification bundle, no instances & \xmark & \xmark & \xmark & \cmark & \cmark & \xmark & \xmark & -- & -- & \dropB 63.5 & \dropC 59.9 & \dropC 60.0 \\
    \emph{w/o} verification bundle, instances kept & \xmark & \xmark & \cmark & \cmark & \cmark & \xmark & \xmark & -- & -- & 69.3 & \dropC 67.9 & \dropB 69.4 \\
    \bottomrule
  \end{tabular}
\end{table}

Ablations (\Cref{tab:ablation,fig:mismatch}(b)) tested which mechanisms controlled these failures.
\begin{itemize}[leftmargin=1.5em, itemsep=2pt, topsep=3pt]
  \item \textbf{Verification and revision.} Removing the verification bundle, which dropped regression verification, revision, and both prompt cues, lowered cross-model accuracy by 18 to 20 points and more than doubled wrong-state trials. Keeping linked instances inside the bundle still lost 9 to 12 points. Freezing libraries at $v_1$ cost both cross-model consumers 5.1 points, and dropping linked instances as well widened the loss on all three consumers.
  \item \textbf{Applicability cues.} Removing the check prompt, compiler guard prompts, or inline source individually gave paired intervals that included zero. Removing all applicability cues together raised mismatched calls two to three times and lowered both cross-model consumers by more than 10 points.
  \item \textbf{Linked instances.} On WorkBench Revisited, withholding linked instances (\ecart{}) lowered accuracy by 5.2 points on DeepSeek-V4-Flash and 5.3 points on Qwen2.5-72B on trials where no artifact was called and examples served as fallback templates. On retail, \ecart{} matched \ecfull{} on DeepSeek-V4-Flash (70.8\% versus 68.3\%), but on Qwen2.5-72B linked instances raised the share of clean calls from 29.4\% to 81.0\% (\Cref{tab:app_tau2_calls}). Among failed \ecfull{} trials, 37 still misused arguments: 26 passed item IDs where \texttt{modify\_items} needed product IDs, and 11 called \texttt{exchange} on pending orders.
\end{itemize}

\begin{table}[tb]
  \centering
  \small
  \caption{Reuse events and first-call matching on WorkBench Revisited (828 trials per arm). A reuse event is the top-ranked retrieved item for retrieval methods and the first artifact call for executable methods (CRAFT omitted; \Cref{sec:app_textual_match}). $\mathrm{Mis.}$ is the mismatched share of events, and $\mathrm{SR_M}$ and $\mathrm{SR_m}$ are success rates on matched and mismatched events. Shading and bold mark the top two executable methods per column.}
  \label{tab:reuse}
  \setlength{\tabcolsep}{3.5pt}
  \begin{tabular}{@{}l*{9}{>{\centering\arraybackslash}p{1.06cm}}@{}}
    \toprule
    & \multicolumn{3}{c}{\textbf{DeepSeek-V4-Flash}} & \multicolumn{3}{c}{\textbf{GLM-5.3 $\to$ Qwen3-480B}} & \multicolumn{3}{c}{\textbf{GLM-5.3 $\to$ Qwen2.5-72B}} \\
    \cmidrule(lr){2-4} \cmidrule(lr){5-7} \cmidrule(lr){8-10}
    \textbf{Method} & \textbf{Mis.}$\downarrow$ & $\mathbf{SR_M}\uparrow$ & $\mathbf{SR_m}$ & \textbf{Mis.}$\downarrow$ & $\mathbf{SR_M}\uparrow$ & $\mathbf{SR_m}$ & \textbf{Mis.}$\downarrow$ & $\mathbf{SR_M}\uparrow$ & $\mathbf{SR_m}$ \\
    \midrule
    \multicolumn{10}{@{}l}{\textit{Retrieved experience (one event per trial)}} \\
    AWM & 31\% & 51 & 27 & 21\% & 51 & 25 & 21\% & 14 & 5 \\
    ReasoningBank & 24\% & 39 & 38 & 20\% & 28 & 35 & 20\% & 7 & 15 \\
    ExpeL & 66\% & 87 & 47 & 73\% & 86 & 41 & 86\% & 82 & 24 \\
    \midrule
    \multicolumn{10}{@{}l}{\textit{Executable experience (first artifact call per trial)}} \\
    LATM & 10\% & 84 & 75 & 32\% & 71 & 31 & 29\% & 74 & 38 \\
    ASI & \shadeB\second{8\%} & 83 & 51 & 19\% & \shadeC\textbf{89} & 34 & 22\% & 85 & 30 \\
    SKILL-DISCO & 17\% & 92 & 58 & 23\% & 88 & 50 & 29\% & 84 & 40 \\
    \ecfull & \shadeB\second{8\%} & \shadeC\textbf{94} & 41 & \shadeB\second{7\%} & \shadeC\textbf{89} & 30 & \shadeB\second{13\%} & \shadeC\textbf{87} & 33 \\
    \rowcolor{green!10}\textbf{\ecours} & \shadeC\textbf{0.4\%} & \shadeB\second{93} & 100$^{\dagger}$ & \shadeC\textbf{2.6\%} & \shadeC\textbf{89} & 42 & \shadeC\textbf{6.4\%} & \shadeB\second{86} & 20 \\
    \bottomrule
  \end{tabular}
  \vspace{2pt}
  \raggedright\scriptsize
  $^{\dagger}$Single mismatched call ($n=1/268$) on DeepSeek-V4-Flash.
\end{table}

\subsection{Instance-Derived Applicability Conditions}
\label{sec:applicability}

\paragraph{Single-turn synthesis (WorkBench Revisited)}
Routing a query to \ecinst{} when its nearest verified learning instance lay outside the top artifact's cluster made \system the most accurate controlled modality on every consumer and the most accurate method overall on both cross-model consumers (\Cref{tab:main}).

Routing lowered first-call mismatches on every consumer (\Cref{tab:reuse}), cut wrong-state reused trials on Qwen2.5-72B from 131 to 70 (\Cref{fig:mismatch}(a)), and, because it made no LLM call, lowered spend below \ecfull{} on all three consumers (\Cref{tab:app_lifecycle}).

\paragraph{Multi-turn tool calling ($\tau^2$-bench retail)}
Order-status and key-domain guards, paired with contrastive applicability notes, blocked 3 invalid calls on DeepSeek-V4-Flash and 19 on Qwen2.5-72B (\Cref{tab:app_tau2_calls}). Under DeepSeek-V4-Flash self-transfer (\Cref{tab:tau2_main}), \system raised \dbsr{} from 68.3\% to 78.3\% ($+10.0$ over \ecfull{}, $+22.5^{*}$ over 11-tool Zero-Shot). Composite \texttt{multi} passes rose from 17 to 29 of 36 and false success claims fell from 32 to 20, at the same \$0.0024 per trial as \ecfull{} (\Cref{tab:app_tau2_ci}).

Under transfer to Qwen2.5-72B, \system gained 8.3 points over \ecfull{} (31 to 41 of 120) at lower cost than both unguarded compiled arms. The gain concentrated in \texttt{modify\_items}, which rose from 0 of 15 under \ecfull{} and \ecart{} to 7 of 15 (\Cref{tab:app_tau2_family}). \ecinst{} remained ahead on composite \texttt{multi} dialogues, 10 of 36 versus 5 of 36, so weaker callers still benefited from full trajectories when planning confirmations across several writes.

\section{Conclusion and Limitations}
\label{sec:conclusion}

We have presented \system, which keeps each compiled tool linked to the verified executions behind it. The links give regression tests for compatible revision and evidence for deciding when a tool applies. Across single-turn synthesis and multi-turn tool calling, executable code carried most of the cross-model gain, compilation cut completion tokens by 38.5\% to 72.5\% at matched accuracy, though dollar spend stayed above \ecinst{}'s, and made revision verifiable, and applicability conditions reduced mismatched calls and false success claims. On composite retail tasks, a weaker consumer still gained more from a complete retrieved trajectory than from single-cluster guarded tools.

Four limitations bound our scope:
\begin{enumerate}[leftmargin=1.5em, itemsep=2pt, topsep=3pt]
  \item \textbf{Deterministic workspaces.} Cluster-wide regression verification assumes resettable CSV or JSON workspaces; extending it to non-deterministic external side effects would require transactional rollbacks or state virtualization.
  \item \textbf{Precondition expressiveness.} While nearest-neighbor membership routing and schema-level domain guards cover scope and entity-key mismatches, richer behavioral invariants, such as cross-table numerical constraints, still rely on compiler-authored precondition checks.
  \item \textbf{Streaming arrival order.} \ecfull{} builds without routing lose up to 6.2 points on DeepSeek-V4-Flash and 5.8 points on Qwen2.5-72B relative to the primary build across task arrival orders (\Cref{tab:app_orders}), leaving order-invariant clustering and periodic consolidation for future work.
  \item \textbf{Weak-caller multi-turn composition.} Single-cluster runtime guards prevent premature writes on $\tau^2$-bench retail but do not replace multi-turn confirmation and planning for weaker callers on composite \texttt{multi} dialogues.
\end{enumerate}

\bibliographystyle{plainnat}
\bibliography{references}

\clearpage
\appendix
\section{Algorithms}
\label{sec:app_algorithms}

This appendix states the three procedures that the main text describes in words. The pseudocode follows our implementation. Names match the paper: a \emph{producer} builds and revises the library between batches, a \emph{consumer} calls it at test time, an \emph{experience instance} is a verified task record, a \emph{cluster} is a group of related instances identified by a stable artifact identifier, and a \emph{version} numbers one publication attempt for that cluster (the \emph{current version} is the most recently accepted artifact). The procedures below follow the WorkBench Revisited configuration.

\subsection{Learning between Batches}
\label{sec:app_learn}

The producer's batch driver in \Cref{alg:learn} first executes every task of the batch against the snapshot accepted at the end of the previous batch, so no task can see a cluster created from the same batch. It then calls \texttt{end\_batch}, which performs three steps: it routes each new verified instance either as a revision proposal for an existing cluster or as evidence for a new cluster, it sends every proposal through the regression verification of \Cref{sec:app_admit}, and it checkpoints the resulting snapshot for the next batch. Routing prefers the artifact that the producer tried and failed with on that task, when the producer's fallback then passed; otherwise it selects the artifact whose linked instances are most similar to the new instance, provided the maximum similarity reaches the clustering threshold of 0.35. An instance that no accepted cluster covers and that is not routed to any cluster becomes part of the pool for new clusters.

Two implementation details affect what the library contains. First, the version of a proposal is the number of earlier publication records for that cluster plus one, so a rejected candidate also consumes a version number. Second, when the compiler returns code identical to the current version and the same required and optional parameters, the proposal is recorded as \emph{unchanged} rather than published: the routed instances are marked as covered for later batch grouping without appending them to \texttt{evidence\_ids}, so they are not replayed on later revisions.

\begin{algorithm}[t]
\footnotesize
\caption{Learning between batches (producer)}
\label{alg:learn}
\begin{algorithmic}[1]
\Require frozen library $\mathcal{L}$, the tasks of one batch, similarity threshold $s_{\min} = 0.35$, minimum cluster size $m = 2$, retrieved items per task $k = 3$
\Ensure verification events and a new frozen snapshot
\State $\mathit{Verified} \gets$ empty list
\State $\mathit{FailedReuse} \gets$ empty map
\For{each task $(x, W)$ in the batch}
  \State $\mathit{Shown} \gets \Call{RetrieveArtifacts}{\mathcal{L}, x, k}$
  \State $\mathit{Precedents} \gets \Call{RetrieveInstances}{\mathcal{L}, x, k}$
  \State $(\mathit{Instance}, \mathit{Status}) \gets \Call{ConsumerCall}{x, W, \mathit{Shown}, \mathit{Precedents}}$
  \Comment{\Cref{alg:consumer}; at most two attempts}
  \If{$\mathit{Status} = \textsc{Verified}$}
    \State append $\mathit{Instance}$ to $\mathit{Verified}$
    \If{the first attempt reused an artifact and its invocation failed, and the task was then verified}
      \State $\mathit{FailedReuse}[\mathit{Instance}] \gets$ that artifact
    \EndIf
  \EndIf
\EndFor
\State add $\mathit{Verified}$ to the instance store
\State $\mathit{Covered} \gets$ instances linked by $\mathcal{L}$, instances of tasks whose reuse passed or was repaired, and instances accepted or left unchanged by earlier proposals
\State $\mathit{Routed} \gets$ empty map from cluster identifier to instance list
\For{each instance $e$ in $\mathit{Verified}$ with $e \notin \mathit{Covered}$}
  \State $z \gets \mathit{FailedReuse}[e]$
  \If{$z$ is unset or not a cluster in $\mathcal{L}$}
    \State $z \gets$ the cluster in $\mathcal{L}$ maximizing $\max_{e' \in \rho_z} s(e, e')$ over its linked instances $\rho_z$, or unset when this maximum is below $s_{\min}$
  \EndIf
  \If{$z$ is set} add $e$ to $\mathit{Routed}[z]$ \EndIf
\EndFor
\For{each cluster identifier $z$ in sorted keys of $\mathit{Routed}$}
  \State $f' \gets \Call{Compile}{z, \text{parent} = \mathcal{L}[z], \text{new} = \mathit{Routed}[z]}$ \Comment{one retry; a second failure is logged}
  \State $\mathit{Event} \gets \Call{Publish}{f'}$ \Comment{\Cref{alg:admit}}
  \If{$\mathit{Event}.\mathit{outcome} \in \{\textsf{accepted}, \textsf{unchanged}\}$}
    \State mark the instances in $\mathit{Routed}[z]$ as covered
  \EndIf
\EndFor
\State refresh $\mathcal{L}$ from the accepted versions
\State $\mathit{Pool} \gets$ learning-phase instances that are not covered and are not cluster-linked copies
\For{each group $G$ in $\Call{Cluster}{\mathit{Pool}, s_{\min}, m, 4}$}
  \If{$G$ was already proposed as a new cluster} \textbf{continue} \EndIf
  \State $z \gets$ next unused identifier; $f' \gets \Call{Compile}{z, \text{parent} = \text{none}, \text{new} = G}$
  \State $\mathit{Event} \gets \Call{Publish}{f'}$
  \If{$\mathit{Event}.\mathit{outcome} = \textsf{accepted}$}
    \State mark $G$ as covered; \textbf{continue}
  \ElsIf{$|G| > 2$}
    \State $P \gets$ the highest-similarity pair in $G$ not tried before, if its similarity is at least $s_{\min}$
    \If{$P$ exists}
      \State $z' \gets$ next unused identifier; $f'' \gets \Call{Compile}{z', \text{parent} = \text{none}, \text{new} = P}$
      \State $\mathit{Event}' \gets \Call{Publish}{f''}$
      \If{$\mathit{Event}'.\mathit{outcome} = \textsf{accepted}$}
        \State mark $P$ as covered
        \State propose $G \setminus P$ as a revision of $z'$; mark it covered when accepted or unchanged
      \EndIf
    \EndIf
  \Else
    \State log the rejected group of two without a fallback pair
  \EndIf
\EndFor
\State checkpoint the new snapshot of $\mathcal{L}$ for the next batch
\end{algorithmic}
\end{algorithm}

\textsc{Compile} returns the candidate code together with an argument object for every new instance, and \textsc{Publish} is \Cref{alg:admit}. When both compile attempts fail, no candidate reaches verification and the proposal is logged as a compile error.

\textsc{Cluster} applies the greedy threshold grouping of \Cref{sec:admission} left to right over the pool, removing each group of two to four instances in turn and dropping singletons. A proposal that fails AST parsing is retried once with the parse error appended to the prompt; a second failure is logged without a candidate. For a revision, the compiler receives the current version and new instances and returns argument objects for all new instances in the same reply.

\subsection{Verification and Revision Check}
\label{sec:app_admit}

One procedure covers both the first verification of a cluster and the verification of a revision. It receives the candidate, the current version when there is one, and the linked instances together with their stored arguments. Required parameters $R$ (those without default values) and optional parameters $O$ (those with literal defaults) are parsed directly from \texttt{def transform(input\_path, output\_path, ...)} via Python's AST. Contract checks run before replay, so a candidate with an incompatible signature is rejected without executing it. The candidate is recorded in the candidate log before replay, including when it is rejected; a rejected revision leaves the current version unchanged.

The argument check has two directions: every parameter named in a new instance's argument object must belong to the candidate's required or optional parameters, and every required parameter must be bound. For instances linked to the previous version, the stored argument objects are reused unchanged. Test-phase instances are never accepted as evidence; only training, learning, and development instances may be linked.

\begin{algorithm}[t]
\footnotesize
\caption{Verification and revision check (\textsc{Publish})}
\label{alg:admit}
\begin{algorithmic}[1]
\Require candidate $f'$ for cluster $z$ with parameter sets $R', O'$; current version $f$ with $R, O$ and linked instances $\rho$ (or none); linked instances $\rho'$ and stored arguments $u_i$ for each; new instances $C \subseteq \rho'$
\Ensure an accepted new current version, or a logged rejection
\State require that $f'$ defines \texttt{transform} with first parameters \texttt{input\_path} and \texttt{output\_path}
\State require that it has no positional-only, variadic, or keyword-only parameters, and that its declared required and optional parameters match the signature
\State require that the parent of $f'$ is the current version of $z$, or is none when no version exists
\State require that this version number of $z$ has not been evaluated before
\If{$f$ exists}
  \State require $R' \subseteq R$ and $R \cup O \subseteq R' \cup O'$ \Comment{\Cref{eq:monotonic}}
  \State require $\rho \subseteq \rho'$
\EndIf
\State require that the linked instances are non-empty and distinct
\State require that every linked instance has phase in \{training, learning, development\}
\For{each new instance $e$ in $C$}
  \State require that $u_e$ names only parameters in $R' \cup O'$
  \State require that $u_e$ names every parameter in $R'$
\EndFor
\State $\mathit{ReplayPassed} \gets \mathrm{true}$
\For{each linked instance $e_i \in \rho'$}
  \State $r \gets$ run $f'$ on a fresh copy of $W_i$ with arguments $u_i$
  \State $\mathit{ReplayPassed} \gets \mathit{ReplayPassed} \wedge{}$ ($r$ exited without error) $\wedge{}$ ($r$ matches $W_i^*$)
\EndFor
\If{$\mathit{ReplayPassed}$}
  \State record $f'$ as the current version of cluster $z$
\Else
  \State log the rejection with the replay results; $f$ stays current
\EndIf
\end{algorithmic}
\end{algorithm}

A replay counts as passed only when the process exits without error, writes a regular output file, and the written output workspace matches the archived accepted output of the instance. A missing or unreadable check makes the replay fail rather than pass. Because the candidate's linked set contains every instance of the previous version, the check is a regression test for the whole cluster, not only for the new evidence.

\subsection{Consumer at Call Time}
\label{sec:app_consumer}

Against a frozen snapshot, the consumer retrieves the top $k=3$ artifacts (ranked by closest linked instruction Jaccard overlap plus one quarter of statement overlap, as in \Cref{sec:boundary}) and $k=3$ instances from other tasks under smoothed inverse-document-frequency overlap, checks whether any artifact covers the request, and otherwise writes a direct solution guided by the retrieved examples.

Execution runs in a fresh sandbox seeded from the initial workspace for every attempt, so the fallback starts from the initial state by construction rather than by an explicit reset. The fallback is forced to be a direct solution: the consumer may not spend the second attempt on another artifact call. It receives the failed source, the error message, and the failed version, but never the evaluator result. A \texttt{ValueError} raised by the artifact is reported as an execution error in the same way as any other nonzero exit. The final output is checked against the task answer only after the consumer has finished.

\begin{algorithm}[t]
\footnotesize
\caption{Consumer at call time}
\label{alg:consumer}
\begin{algorithmic}[1]
\Require instruction $x$, initial workspace $W$, frozen library $\mathcal{L}$, retrieved items per list $k = 3$
\Ensure an output workspace, or a recorded generation error
\State $\mathit{Artifacts} \gets \Call{RetrieveArtifacts}{\mathcal{L}, x, k}$
\State $\mathit{Precedents} \gets \Call{RetrieveInstances}{\mathcal{L}, x, k}$ from other tasks
\State $\mathit{Feedback} \gets \text{none}$
\For{$\mathit{attempt} = 1, 2$}
  \State $\mathit{RequireDirect} \gets (\mathit{attempt} = 2)$ or $\mathit{Artifacts} = \emptyset$
  \State $\mathit{Decision} \gets \Call{ConsumerModel}{x, W, \mathit{Artifacts}, \mathit{Precedents}, \mathit{Feedback}, \mathit{RequireDirect}}$
  \If{the reply cannot be parsed, or its mode, artifact, or argument object violates the rules below}
    \If{$\mathit{attempt} = 1$}
      \State $\mathit{Feedback} \gets$ the error; \textbf{continue}
    \Else
      \State record a generation error and stop
    \EndIf
  \EndIf
  \If{$\mathit{Decision}.\mathrm{mode} = \textsf{reuse}$}
    \State the consumer has checked the request against the applicability statement, the signature, and any shown code
    \State the system checks that the artifact is in $\mathit{Artifacts}$ and that the arguments bind every required parameter and nothing outside $R \cup O$
  \Else
    \State take the new direct solution and derive its contract from its signature; its argument object must bind exactly the required parameters
  \EndIf
  \State create a fresh copy of $W$ and invoke \texttt{transform} with the task input and the argument object
  \If{the process exited without error and wrote an output file}
    \State \textbf{break}
  \EndIf
  \State $\mathit{Feedback} \gets$ (failed source, error message, failed version)
\EndFor
\State check the final output against the task answer; the result is not shown to the consumer
\end{algorithmic}
\end{algorithm}

\subsection{A Published Artifact}
\label{sec:app_artifact}

The listing below is the second version of cluster \texttt{artifact\_008} from the DeepSeek-V4-Flash producer run. The first version was compiled from two instances, renaming the last event on November 30 and on December 4, and took the required parameters \texttt{date} and \texttt{new\_name}. In the second batch a new instance asked to rename the next \emph{Year-End Performance Assessment} meeting, which the first version cannot express. The second version adds the optional parameter \texttt{query}, makes the two old parameters optional, and turns the two search modes into an explicit choice, with a \texttt{ValueError} when neither a date nor a query is given. Because both parameters default to \texttt{None}, this guard is reachable. The linked set grew from two instances to three, and the new version replays all three. Blank lines are omitted from the listing; the identifier and version are given in the caption.

Applicability statement of this artifact: ``Renames a calendar event to a new name, either the last event on a specified date or the next upcoming event matching a query, depending on which parameters are provided''.

\begin{lstlisting}[style=ecpython, basicstyle=\ttfamily\footnotesize, breakautoindent=false, breakindent=0pt, aboveskip=6pt, belowskip=6pt, caption={Artifact \texttt{artifact\_008}, version v2. Blank lines are omitted and long lines are wrapped.}]
import json
def transform(input_path, output_path, date=None, new_name=None, query=None):
    with open(input_path, 'r') as f:
        data = json.load(f)
    now = data.get('now', '')
    from src.tools.toolkits import all_tools
    tools = {t.name: t for t in all_tools}
    if date is not None:
        result = tools["calendar.search_events"](time_min=date + " 00:00:00", time_max=date + " 23:59:59")
        events = json.loads(result)
        if not events:
            actions = []
        else:
            last_event = max(events, key=lambda e: e["event_start"])
            event_id = last_event["event_id"]
            actions = ['calendar.update_event.func(event_id=' + json.dumps(event_id) + ', field=' + json.dumps("event_name") + ', new_value=' + json.dumps(new_name) + ')']
    elif query is not None:
        events_str = tools["calendar.search_events"](query=query, time_min=now)
        events = json.loads(events_str)
        actions = []
        if events:
            events_sorted = sorted(events, key=lambda e: e.get("event_start", ""))
            next_event = events_sorted[0]
            event_id = next_event.get("event_id")
            if event_id:
                actions.append('calendar.update_event.func(event_id=' + json.dumps(str(event_id)) + ', field=' + json.dumps("event_name") + ', new_value=' + json.dumps(new_name) + ')')
    else:
        raise ValueError("Either date or query must be provided")
    with open(output_path, 'w') as f:
        json.dump(actions, f)
\end{lstlisting}

The revision illustrates the contract rule of \Cref{eq:monotonic}: the required set shrinks from two parameters to none, the new parameter is optional, no old call needs a new argument, and the old calls with a date and a new name replay unchanged. The guard is requested by the compiler prompt and is not checked by regression verification beyond the fact that it does not fire on the linked instances. It is also incomplete: nothing rejects a call without \texttt{new\_name}, which would emit an update with a null name. The checked part of the boundary remains the replay; the statement and the guard depend on the compiler and the consumer.

\subsection{Multi-Turn Tool-Calling Adapter on \texorpdfstring{$\tau^2$}{tau2}-Bench Retail}
\label{sec:app_tau2_alg}

\begingroup\sloppy
On $\tau^2$-bench retail~\citep{barres2025tau2}, the environment runs an interactive multi-turn dialogue of up to 60 steps between the assistant and a customer simulated by \texttt{DeepSeek-V4-Flash}. In our primitive-database setting \texttt{RetailPrimTools}, the seven composite retail write tools (\texttt{cancel\_pending\_order}, \texttt{modify\_pending\_order\_address}, \texttt{modify\_pending\_order\_items}, \texttt{modify\_pending\_order\_payment}, \texttt{modify\_user\_address}, \texttt{exchange\_delivered\_order\_items}, and \texttt{return\_delivered\_order\_items}) are removed and replaced by low-level JSON database primitives \texttt{db\_get(table, record\_id)} and \texttt{db\_set(table, record\_id, value)} alongside existing read and calculator helpers.
\par\endgroup

\begin{itemize}[leftmargin=1.5em, itemsep=2pt, topsep=3pt]
  \item \textbf{Experience instances and verification replay:} When a learning task succeeds under semantic database evaluation, its first visible customer request, initial database snapshot $W_i$, primitive tool-call trace $c_i$, and verified final database snapshot $W_i^*$ are archived as a verified experience instance and clustered purely from visible dialogue and database diffs without reading gold actions. Candidate artifacts define \texttt{apply(tools, **kwargs)} over a sandboxed database bridge inside an isolated subprocess on a temporary database copy before schema validation and atomic commit. Verification in \Cref{alg:admit} replays \texttt{apply} on a fresh copy of $W_i$ for every linked instance in the cluster and requires exact semantic database match against $W_i^*$.
  \item \textbf{Call-time exposure:} At test time in \texttt{LibraryPrimTools}, accepted artifacts are callable through \texttt{apply\_artifact(artifact\_id, arguments)} alongside the 11 primitive tools under a single preset neutral prompt. The consumer may invoke zero, one, or multiple artifacts for compositional execution on \texttt{multi}-write requests, and fall back to \texttt{db\_get} or \texttt{db\_set} within the same conversation. In \ecinst, instance retrieval triggers only after observing the first visible customer utterance.
\end{itemize}

\clearpage
\section{Implementation, Baseline, and Reproducibility Details}
\label{sec:appendix}

\subsection{Benchmark Protocol, Models, and Pricing}
\label{sec:app_pricing}

\Cref{tab:app_setup} summarizes both benchmark environments, task splits, consumer tracks, and evaluation metrics. All producer and consumer runs use the DeepInfra inference API inside deterministic local workspaces, running Python~3.11 for WorkBench Revisited and isolated Python~3.12 worker processes for $\tau^2$-bench retail. \Cref{tab:app_models} lists exact model identifiers, per-million token list rates, and prompt-cache multipliers. On WorkBench Revisited (\Cref{tab:app_lifecycle}), dollar costs sum provider-billed per-call charges across all decision and compilation logs, pricing token-only build and guard summaries at list rates. On $\tau^2$-bench retail (\Cref{tab:app_tau2_ci}), token counts are summed across all agent, simulated-user, and natural-language judge calls and priced at list rates, reflecting GLM-5.3-Flash's updated list rate of \$0.30/\$0.90 per million tokens during the retail evaluation.

\begin{table*}[t]
  \centering
  \small
  \caption{Summary of benchmarks, task splits, model tracks, and evaluation protocol.}
  \label{tab:app_setup}
  \setlength{\tabcolsep}{4.5pt}
  \begin{tabular}{@{}p{2.5cm}>{\raggedright\arraybackslash}p{6.6cm}>{\raggedright\arraybackslash}p{6.6cm}@{}}
    \toprule
    \textbf{Dimension} & \textbf{WorkBench Revisited}~\citep{workbench2024,workbenchrevisited2026} & \textbf{$\tau^2$-bench retail}~\citep{barres2025tau2} \\
    \midrule
    Environment & Five CSV domains (analytics, calendar, email, project management, CRM); single-turn Python synthesis & JSON retail database; 11 base tools after replacing seven composite writes with \texttt{db\_get} and \texttt{db\_set}; artifact tools vary by condition \\
    Task splits & 207 learn, 69 dev, 276 test, 138 reserve across 69 templates (10 instantiations each) & 62 learn, 12 dev, 40 test across 9 action categories \\
    Test budget & 2 attempts per episode; 3 seeds $=$ 828 trials/cell & Up to 60 turns with user simulator; 3 seeds $=$ 120 trials/cell \\
    Same-model track & DeepSeek-V4-Flash (self-transfer) & DeepSeek-V4-Flash (self-transfer) \\
    Cross-model tracks & GLM-5.3 $\to$ Qwen3-480B, Qwen2.5-72B & GLM-5.3 $\to$ Qwen2.5-72B \\
    Order builds & 3 task permutations on DeepSeek-V4-Flash and GLM-5.3 libraries & Primary build (single arrival order) \\
    Primary metrics & Exact workspace match $\mathrm{SR}$, $\mathrm{LowT}$, mean output tokens $\mathrm{OutTok}$ & Semantic match $\dbsr$, write-covered $\mathrm{WC}$, DB+NL where available, false success claims \\
    \bottomrule
  \end{tabular}
\end{table*}

\begin{table*}[t]
  \centering
  \small
  \caption{Exact model identifiers and DeepInfra API pricing in USD per million tokens. $^{\S}$GLM-5.3-Flash was billed at \$0.150/\$0.500 during WorkBench Revisited runs and at DeepInfra's updated list rate of \$0.300/\$0.900 during the later $\tau^2$-bench library build.}
  \label{tab:app_models}
  \setlength{\tabcolsep}{5pt}
  \begin{tabular}{@{}llccc@{}}
    \toprule
    \textbf{Role} & \textbf{Model identifier} & \textbf{Input} & \textbf{Output} & \textbf{Cached input} \\
    \midrule
    Same-model & \texttt{deepseek-ai/DeepSeek-V4-Flash-0731} & \$0.060 & \$0.180 & $0.25\times$ \\
    Cross producer & \texttt{zai-org/GLM-5.3-Flash}$^{\S}$ & \$0.150 & \$0.500 & $0.20\times$ \\
    Cross consumer & \texttt{Qwen/Qwen3-Coder-480B-A35B-Instruct-Turbo} & \$0.300 & \$1.000 & $0.33\times$ \\
    Cross consumer & \texttt{Qwen/Qwen2.5-72B-Instruct} & \$0.360 & \$0.400 & none \\
    \bottomrule
  \end{tabular}
\end{table*}

\subsection{Additional Metric and Reuse-Event Definitions}
\label{sec:app_metrics}

On WorkBench Revisited, $\mathrm{SR}$ is the percentage of test trials whose output workspace exactly matches the gold workspace within two attempts, and $\mathrm{LowT}$ counts how many of the 69 templates have mean success below one third. $\mathrm{SR_M}$ and $\mathrm{SR_m}$ denote trial success rates conditioned on matched and mismatched reuse events (\Cref{sec:metrics}). \emph{Template coverage} is the share of test trials whose template appears among the sources of at least one published executable tool.

\subsection{External Baseline Implementation Protocols}
\label{sec:app_baselines}

To ensure controlled comparison on identical task splits and two-attempt execution budgets, all baselines run through the same workspace harness, 8,192-token completion cap, and \texttt{bwrap} evaluator:
\begin{itemize}[leftmargin=1.5em, itemsep=2pt, topsep=3pt]
  \item \textbf{Precedent-Text}: Retrieves the top five natural-language task descriptions of solved learning tasks without executable code or distilled rules, isolating raw textual task reminders from distilled playbooks.
  \item \textbf{ExpeL and ExpeL-Insights}~\citep{expel2024}: Following the official implementation, ExpeL runs one self-play pass with an empty library and a two-attempt Reflexion retry across all 207 learning tasks on each target model, solving 66 tasks on DeepSeek-V4-Flash, 52 on Qwen3-480B, and 25 on Qwen2.5-72B. It then refines rules via \texttt{AGREE}, \texttt{EDIT}, \texttt{ADD}, and \texttt{REMOVE} over fail-to-success pairs and eight-trajectory batches, pruning rules with non-positive votes and keeping at most 20. At test time, ExpeL injects surviving rules alongside top-3 lexically similar self-solved trajectories within a 1,200-token few-shot cap, whereas ExpeL-Insights transfers only the producer's rules.
  \item \textbf{AWM}~\citep{agentworkflowmemory2024}, \textbf{ReasoningBank}~\citep{reasoningbank2026}, and \textbf{Trace2Skill}~\citep{trace2skill2026}: These methods induce structured workflow summaries, contrastive success/failure reasoning items, and analyzer-synthesized skill playbooks respectively over the producer's 207-task learning run, retrieving the top five entries per test query without raw trajectories.
  \item \textbf{ACE}~\citep{ace2026}: Evaluated in frozen build-only mode so that no test episode updates library state. A reflector reads the producer's learning trajectories in batches of eight, tagging existing playbook bullets as helpful or harmful; a curator appends new bullets on APIs, strategies, and pitfalls while deduplicating. Net-harmful bullets are pruned, leaving 124 bullets for DeepSeek-V4-Flash and 94 for GLM-5.3-Flash, injected in full into the consumer system prompt.
  \item \textbf{LATM}~\citep{cai2023toolmakers}, \textbf{CRAFT}~\citep{craft2024}, \textbf{ASI}~\citep{inducingprogrammaticskills2025}, and \textbf{SKILL-DISCO}~\citep{skilldisco2026}: Each method induces callable Python functions from the same producer trajectories. LATM writes one tool per group of two to four similar tasks, CRAFT abstracts a tool from each solved task and deduplicates the set, ASI writes one skill per verified trajectory, and SKILL-DISCO distills trajectory clusters into specifications before generating code. Every tool is replayed on its source trajectories with the benchmark checker before publication, and failing tools are discarded. All executable methods therefore share a pre-publication replay check; they differ in how many instances the check covers and what remains linked afterward.
\end{itemize}

To verify whether same-model WorkBench gaps among executable baselines arise from call-time access to verified code instances rather than tool-induction mechanics alone, \Cref{tab:app_fairness} augments all four native executable baselines on DeepSeek-V4-Flash with top-three code instances from either the writeback-free pure store \ecinst or the full-system shared store. Under matched pure instances, all four baselines converge within sampling noise of \ecfull. CRAFT reaches 75.5\% only when supplied with the shared store containing replay-verified writebacks, remaining statistically indistinguishable from standalone shared-store code readout at 74.2\%.

\begin{table}[t]
  \centering
  \small
  \caption{Matched code-instance fairness check on WorkBench Revisited for DeepSeek-V4-Flash over 828 trials per cell. \emph{Native} follows each baseline's published protocol from \Cref{tab:main}; \emph{+ Pure \ecinst} appends the top-3 retrieved code instances from the writeback-free store, where \ecinst{} alone scores 70.0\%; and \emph{+ Shared code} appends the top-3 entries from the full-system store with replay-verified writebacks, where shared-store code alone scores 74.2\%. $\Delta_{\mathrm{EC}}$ reports \emph{+ Pure \ecinst} minus \ecfull{} at 71.6\%, with $^{*}$ marking a 95\% task-clustered interval excluding zero.}
  \label{tab:app_fairness}
  \setlength{\tabcolsep}{4.5pt}
  \begin{tabular}{@{}lcccc@{}}
    \toprule
    \textbf{Executable Baseline} & \textbf{Native} & \textbf{+ Pure \ecinst} & $\boldsymbol{\Delta_{\mathrm{EC}}}$ & \textbf{+ Shared code} \\
    \midrule
    CRAFT & 72.1 & 72.6 & $+1.0\phantom{^{*}}$ & 75.5 \\
    SKILL-DISCO & 66.3 & 74.0 & $+2.4\phantom{^{*}}$ & 72.5 \\
    ASI & 65.3 & 70.2 & $-1.4\phantom{^{*}}$ & 70.5 \\
    LATM & 40.7 & 69.2 & $-2.4\phantom{^{*}}$ & 73.0 \\
    \bottomrule
  \end{tabular}
\end{table}

\subsection{Batch Evolution and GLM-5.3 Self-Use}
\label{sec:app_glm_self}

While \Cref{tab:revision} and \Cref{fig:evolution} in the main text report full cluster-level revision pass counts, held-out test-call replay, and per-batch test accuracy across consumers, this section summarizes GLM-5.3 producer self-consumption. Under self-consumption, GLM-5.3 solves 163 of 207 learning episodes across three batches, accepting 29 artifact clusters and 12 revisions across nine clusters while rejecting one candidate cluster and one revision. On the 276 held-out test tasks across three seeds, GLM-5.3 improves from 49.9\% zero-shot to 82.2\% under \ecart, 82.9\% under \emph{w/o} revision (frozen at $v_1$), and 83.1\% under \ecfull, invoking an artifact on 83.5\% of trials and reducing mean output tokens from 514 to 188 per task.

\subsection{Reuse-Event Decomposition}
\label{sec:app_decomp}

\Cref{tab:app_decomp} lists the observational mix versus within-group decomposition underlying \Cref{tab:reuse} and \Cref{sec:failure}. The mix term is \ecfull minus the reweighted score $\sum_g \pi^{\mathrm{B}}_g s^{\mathrm{EC}}_g$; the within-group term is the reweighted score minus the baseline. On DeepSeek-V4-Flash, trials without an artifact call succeed in 51\% of cases under \ecfull versus 36\% under ASI, accounting for most of the overall margin.

\begin{table}[t]
  \centering
  \small
  \caption{Gap between \ecfull and each executable baseline (points), split into event mix and within-group success.}
  \label{tab:app_decomp}
  \begin{tabular}{@{}llccc@{}}
    \toprule
    \textbf{Consumer} & \textbf{Baseline} & \textbf{Gap} & \textbf{Mix} & \textbf{Within groups} \\
    \midrule
    \multirow{3}{*}{Qwen3-480B} & ASI & 5.2 & 6.1 & $-0.9$ \\
     & SKILL-DISCO & 12.6 & 13.5 & $-0.9$ \\
     & LATM & 26.6 & 14.3 & 12.3 \\
    \midrule
    \multirow{3}{*}{Qwen2.5-72B} & ASI & 6.6 & 3.9 & 2.7 \\
     & SKILL-DISCO & 12.3 & 12.5 & $-0.2$ \\
     & LATM & 22.2 & 12.1 & 10.1 \\
    \bottomrule
  \end{tabular}
\end{table}

\subsection{Template Coverage of the Executable Libraries}
\label{sec:app_coverage}

\Cref{tab:app_coverage} reports how many of the 69 WorkBench templates appear among the source templates of at least one published executable tool and the resulting share of covered test trials. On DeepSeek-V4-Flash, \ecfull covers fewer templates than ASI but outperforms it primarily on trials without an artifact call (\Cref{sec:app_decomp}).

\begin{table}[t]
  \centering
  \small
  \caption{Template coverage of executable libraries on WorkBench Revisited: covered templates out of 69 and percentage of covered test trials.}
  \label{tab:app_coverage}
  \begin{tabular}{@{}lcccc@{}}
    \toprule
    & \multicolumn{2}{c}{\textbf{DeepSeek-V4-Flash}} & \multicolumn{2}{c}{\textbf{GLM-5.3-Flash libraries}} \\
    \cmidrule(lr){2-3} \cmidrule(l){4-5}
    \textbf{Library} & \textbf{Templates} & \textbf{Trials} & \textbf{Templates} & \textbf{Trials} \\
    \midrule
    LATM & 25 & 36.2 & 45 & 65.2 \\
    ASI & 51 & 73.9 & 61 & 88.4 \\
    SKILL-DISCO & 34 & 49.3 & 46 & 66.7 \\
    \ecfull & 43 & 62.3 & 62 & 89.9 \\
    \bottomrule
  \end{tabular}
\end{table}

\subsection{Match Labels for Textual Methods}
\label{sec:app_textual_match}

Textual memories do not store explicit links to their source learning tasks. We assign an AWM workflow or ReasoningBank memory the templates of the learning tasks whose descriptions appear in its query text; a retrieved item counts as matched whenever one of those source templates matches the test template. For ExpeL the label is exact because it retrieves task-indexed trajectories from each consumer's self-play run, where lexical-overlap retrieval concentrates on only 35, 30, and 16 of the 69 templates across DeepSeek-V4-Flash, Qwen3-480B, and Qwen2.5-72B. Trace2Skill, ExpeL-Insights, and ACE merge trajectories into a single playbook without per-event source links and are omitted from \Cref{tab:reuse}. Likewise, CRAFT deduplicates tools without per-tool template provenance and rarely triggers standalone tool calls on DeepSeek-V4-Flash, so it is omitted from \Cref{tab:reuse,tab:app_decomp,tab:app_coverage}.

\subsection{Lifecycle Cost Breakdown}
\label{sec:app_lifecycle}

In \Cref{tab:app_lifecycle}, \emph{Library} sums producer learning over 207 tasks (or consumer self-play for ExpeL) together with memory or tool construction and \system revisions, while \emph{Use} sums consumer inference across all 828 test trials.

\begin{table*}[t]
  \centering
  \small
  \caption{WorkBench Revisited lifecycle cost in USD. \emph{Library} sums learning, building, and revision; \emph{Use} covers all 828 test trials; \emph{Total} is their sum. For \ecours{}, \emph{Use} sums selected-branch consumer spend from the logged \ecfull{} and \ecinst{} branches (routing uses zero LLM calls); \emph{Library} charges the compiled-library build cost because a single \system{} learning pass produces both the verified instance store and the compiled library (summing the two separate offline build runs without deduplicating shared learning would add \$0.097 on DeepSeek-V4-Flash and \$0.177 on GLM-5.3, giving un-deduplicated totals of \$0.528 / \$2.011 / \$3.065).}
  \label{tab:app_lifecycle}
  \setlength{\tabcolsep}{3.2pt}
  \begin{tabular}{@{}l*{3}{rrr}@{}}
    \toprule
    & \multicolumn{3}{c}{\textbf{DeepSeek-V4-Flash}} & \multicolumn{3}{c}{\textbf{GLM-5.3 $\to$ Qwen3-480B}} & \multicolumn{3}{c}{\textbf{GLM-5.3 $\to$ Qwen2.5-72B}} \\
    \cmidrule(lr){2-4} \cmidrule(lr){5-7} \cmidrule(lr){8-10}
    \textbf{Method} & \textbf{Library} & \textbf{Use} & \textbf{Total} & \textbf{Library} & \textbf{Use} & \textbf{Total} & \textbf{Library} & \textbf{Use} & \textbf{Total} \\
    \midrule
    Zero-Shot & 0.000 & 0.251 & 0.251 & 0.000 & 0.903 & 0.903 & 0.000 & 1.072 & 1.072 \\
    \midrule
    Precedent-Text & 0.000 & 0.289 & 0.289 & 0.000 & 1.652 & 1.652 & 0.000 & 2.521 & 2.521 \\
    AWM & 0.140 & 0.305 & 0.445 & 0.252 & 2.256 & 2.507 & 0.252 & 3.835 & 4.087 \\
    ReasoningBank & 0.207 & 0.312 & 0.520 & 0.343 & 2.340 & 2.683 & 0.343 & 3.920 & 4.263 \\
    Trace2Skill & 0.264 & 0.354 & 0.618 & 0.415 & 1.981 & 2.396 & 0.415 & 3.744 & 4.159 \\
    ExpeL-Insights & 0.194 & 0.244 & 0.439 & 0.311 & 1.882 & 2.192 & 0.311 & 3.218 & 3.529 \\
    ExpeL & 0.107 & 0.248 & 0.355 & 0.409 & 1.448 & 1.856 & 0.680 & 2.416 & 3.096 \\
    ACE & 0.335 & 0.369 & 0.704 & 0.531 & 2.865 & 3.396 & 0.531 & 4.922 & 5.453 \\
    \midrule
    LATM & 0.144 & 0.248 & 0.391 & 0.280 & 1.249 & 1.529 & 0.280 & 2.133 & 2.413 \\
    CRAFT & 0.142 & 0.254 & 0.396 & 0.273 & 1.663 & 1.936 & 0.273 & 2.681 & 2.953 \\
    ASI & 0.159 & 0.175 & 0.334 & 0.296 & 0.999 & 1.295 & 0.296 & 1.858 & 2.154 \\
    SKILL-DISCO & 0.198 & 0.228 & 0.427 & 0.392 & 1.483 & 1.875 & 0.392 & 2.656 & 3.048 \\
    \midrule
    \ectext & 0.097 & 0.224 & 0.320 & 0.177 & 1.333 & 1.509 & 0.177 & 2.633 & 2.810 \\
    \ecinst & 0.097 & 0.227 & 0.324 & 0.177 & 1.106 & 1.282 & 0.177 & 2.052 & 2.229 \\
    \emph{Code, shared (diagnostic)} & 0.169 & 0.220 & 0.390 & 0.350 & 1.163 & 1.514 & 0.350 & 2.208 & 2.559 \\
    \emph{w/o} verif. bundle, no inst. & 0.167 & 0.279 & 0.446 & 0.368 & 1.394 & 1.762 & 0.368 & 2.192 & 2.560 \\
    \emph{w/o} verif. bundle, w/ inst. & 0.167 & 0.245 & 0.412 & 0.368 & 1.788 & 2.156 & 0.368 & 2.886 & 3.254 \\
    \ecart & 0.169 & 0.409 & 0.578 & 0.350 & 2.056 & 2.406 & 0.350 & 2.441 & 2.791 \\
    \emph{w/o} inline source & 0.169 & 0.204 & 0.373 & 0.350 & 1.363 & 1.713 & 0.350 & 2.519 & 2.870 \\
    \ecfull & 0.169 & 0.301 & 0.471 & 0.350 & 1.775 & 2.126 & 0.350 & 2.920 & 3.271 \\
    \rowcolor{green!10}\textbf{\ecours} & 0.169 & 0.262 & 0.431 & 0.350 & 1.484 & 1.834 & 0.350 & 2.538 & 2.888 \\
    \bottomrule
  \end{tabular}
\end{table*}


\subsection{Arrival-Order Build Ledger}
\label{sec:app_orders}

\Cref{tab:app_orders} details the six independent WorkBench learning-stream builds across three arrival orders per producer.

\begin{table*}[t]
  \centering
  \small
  \caption{WorkBench Revisited build-order sensitivity across three independent learning-stream permutations per producer. Clust., Rev., and Rej.\ count published clusters, accepted revisions, and rejected publications. $\Delta_{\mathrm{ord0}}$ is success minus the primary build (pp); $^{*}$ marks a 95\% task-paired interval excluding zero.}
  \label{tab:app_orders}
  \setlength{\tabcolsep}{7pt}
  \begin{tabular}{@{}lccccc@{}}
    \toprule
    \textbf{Build} & \textbf{Clust.} & \textbf{Rev.} & \textbf{Rej.} & \textbf{SR (\%)} & $\boldsymbol{\Delta_{\mathrm{ord0}}}$ \\
    \midrule
    \multicolumn{6}{@{}l}{\textit{WorkBench Revisited: DeepSeek-V4-Flash (Zero-Shot 35.7\%, 828 trials)}} \\
    Order 0 (main) & 22 & 8 & 20 & 71.6 & -- \\
    Order 1 & 23 & 4 & 11 & 68.2 & $-3.4\phantom{^{*}}$ \\
    Order 2 & 20 & 7 & 12 & 65.5 & $-6.2^{*}$ \\
    \midrule
    \multicolumn{6}{@{}l}{\textit{WorkBench Revisited: GLM-5.3 $\to$ Qwen2.5-72B (Zero-Shot 9.1\%, 828 trials)}} \\
    Order 0 (main) & 29 & 12 & 2 & 78.3 & -- \\
    Order 1 & 25 & 7 & 7 & 72.5 & $-5.8^{*}$ \\
    Order 2 & 26 & 14 & 4 & 72.8 & $-5.4^{*}$ \\
    \bottomrule
  \end{tabular}
\end{table*}

\subsection{\texorpdfstring{$\tau^2$}{tau2}-Bench Retail Protocol and Supplementary Breakdowns}
\label{sec:app_tau2_setup}

\paragraph{Task categories and evaluation}
The 114 retail tasks of $\tau^2$-bench~\citep{barres2025tau2} are stratified into 62 learning, 12 development, and 40 held-out test tasks spanning seven single-write categories (\texttt{exchange}, \texttt{return}, \texttt{modify\_items}, \texttt{cancel}, \texttt{address}, \texttt{payment}, and \texttt{user\_address}), \texttt{read\_only} queries, and composite \texttt{multi} dialogues. Among the 40 test tasks, 20 fall into the four canonical single-write categories forming the 60-trial $\mathrm{WC}$ subset, 4 are \texttt{read\_only}, 12 are composite \texttt{multi}, and 4 belong to rare uncovered single-write categories.

Primary metric \dbsr{} verifies semantic JSON equivalence against the gold post-task database state with set equality on item-ID lists, \$0.011 numerical tolerance, and sequential replay for bundled edits. Across all 1,440 evaluation trials (1,320 consumer trials across eleven arms plus 120 GLM-5.3 reference trials), natural-language assertion judging completed with zero judge errors. \dbsr{} coincided with strict DB+NL on every unguarded DeepSeek-V4-Flash arm and on GLM-5.3 Zero-Shot; one DeepSeek-V4-Flash \system trial (task~68, seed~3) and seven Qwen2.5-72B trials (five across unguarded arms and two on \system) passed database verification without satisfying all natural-language assertions. Because upstream \texttt{multi} test task~64 raises an exception during gold-action replay, \Cref{tab:app_tau2_ci} reports both the full 40-task split and the 39-task sensitivity subset excluding task~64.

\paragraph{Library construction and invocation diagnostics}
On the 62-task learning split, DeepSeek-V4-Flash archived 41 verified visible-dialogue instances at \$0.21 in API spend, accepting \texttt{exchange} $v_3$, \texttt{return} $v_1$, and \texttt{cancel} $v_1$ while rejecting four defective candidates across \texttt{exchange} and \texttt{modify\_items}. GLM-5.3-Flash archived 46 verified instances at \$0.36 in API spend, accepting \texttt{exchange} $v_1$, \texttt{return} $v_1$, and \texttt{modify\_items} $v_2$ after rejecting an initial variant-mapping bug in \texttt{modify\_items} $v_1$ and an inverted gift-card refund sign in \texttt{cancel} $v_1$. \Cref{tab:app_tau2_ci} reports extended metrics, 95\% intervals, and per-trial costs, \Cref{tab:app_tau2_calls} summarizes compiled-tool invocation diagnostics, and \Cref{tab:app_tau2_family} breaks down passes across all test categories.

\begin{table*}[t]
  \centering
  \footnotesize
  \caption{Extended $\tau^2$-bench retail results across 40 tasks and three seeds ($N=120$ deduplicated graded trials per arm, zero NL judge errors). $\Delta$ and its 95\% paired task-bootstrap interval (10,000 resamples, seed~42) are measured against consumer 11-tool Zero-Shot; $^{*}$ marks intervals excluding zero. \emph{Excl.\ 64} reports \dbsr{} on the 39 tasks ($N=117$) excluding upstream-exception task~64. \emph{\$/tr.} reports mean deduplicated evaluation cost per trial excluding library construction (\$0.21 for DeepSeek-V4-Flash; \$0.36 for GLM-5.3). Stock 16-tool Zero-Shot is shown as an upper-bound reference and excluded from bold highlighting.}
  \label{tab:app_tau2_ci}
  \setlength{\tabcolsep}{4pt}
  \begin{tabular}{@{}lccccccc@{}}
    \toprule
    \textbf{Condition} & \textbf{DB-SR}$\uparrow$ & \textbf{DB+NL}$\uparrow$ & \textbf{WC}$\uparrow$ & $\boldsymbol{\Delta}$ \textbf{[95\% CI]} & \textbf{Excl.\ 64}$\uparrow$ & \textbf{False cl.}$\downarrow$ & \textbf{\$/tr.}$\downarrow$ \\
    \midrule
    \multicolumn{8}{@{}l}{\textit{DeepSeek-V4-Flash (DeepSeek-V4-Flash library, 120 trials per arm)}} \\
    Zero-Shot (Stock 16) & 90.8 & 90.8 & 85.0 & $+35.0^{*}$ $[+20.8, +49.2]$ & 91.5 & 8 & .0021 \\
    Zero-Shot (11 prim.) & 55.8 & 55.8 & 60.0 & -- & 55.6 & 45 & \textbf{.0021} \\
    \ecinst{} (Turn-1) & 62.5 & 62.5 & 68.3 & $+6.7\phantom{^{*}}$ $[-3.3, +16.7]$ & 63.2 & 39 & .0023 \\
    \ecart & 70.8 & 70.8 & \textbf{73.3} & $+15.0^{*}$ $[+2.5, +27.5]$ & 71.8 & 30 & .0022 \\
    \ecfull & 68.3 & 68.3 & \textbf{73.3} & $+12.5^{*}$ $[+0.8, +24.2]$ & 70.1 & 32 & .0024 \\
    \rowcolor{green!10}\textbf{\ecours{} (ours)} & \textbf{78.3} & \textbf{77.5} & \textbf{73.3} & $\mathbf{+22.5^{*}}$ $[+9.2, +35.8]$ & \textbf{79.5} & \textbf{20} & .0024 \\
    \midrule
    \multicolumn{8}{@{}l}{\textit{GLM-5.3 $\to$ Qwen2.5-72B (GLM-5.3 library, 120 trials per arm)}} \\
    GLM-5.3 Zero-Shot (11 ref.) & 69.2 & 69.2 & 66.7 & -- & 70.1 & 27 & .0035 \\
    Zero-Shot (11 prim.) & 26.7 & 25.0 & 36.7 & -- & 27.4 & \textbf{64} & .0351 \\
    \ecinst{} (Turn-1) & \textbf{35.0} & \textbf{34.2} & 40.0 & $+8.3^{*}$ $[+0.8, +15.8]$ & \textbf{35.9} & \textbf{64} & \textbf{.0339} \\
    \ecart & 23.3 & 22.5 & 33.3 & $-3.3\phantom{^{*}}$ $[-9.2, +2.5]$ & 23.9 & 73 & .0421 \\
    \ecfull & 25.8 & 25.0 & 36.7 & $-0.8\phantom{^{*}}$ $[-10.8, +8.3]$ & 26.5 & 75 & .0445 \\
    \rowcolor{green!10}\textbf{\ecours{} (ours)} & 34.2 & 32.5 & \textbf{46.7} & $+7.5\phantom{^{*}}$ $[-2.5, +17.5]$ & 34.2 & 65 & .0410 \\
    \bottomrule
  \end{tabular}
\end{table*}

\begin{table}[t]
  \centering
  \small
  \caption{Compiled-tool invocation diagnostics on $\tau^2$-bench retail across 120 test trials per arm. \emph{Reused} counts trials with at least one artifact call, \emph{Reuse DB-OK} counts reused trials passing semantic database verification, and \emph{Clean calls} reports error-free invocations over total calls (including 3 guard-blocked calls on DeepSeek-V4-Flash self-transfer and 19 on GLM-5.3 $\to$ Qwen2.5-72B for \system).}
  \label{tab:app_tau2_calls}
  \setlength{\tabcolsep}{4pt}
  \begin{tabular}{@{}llccc@{}}
    \toprule
    \textbf{Track} & \textbf{Condition} & \textbf{Reused} & \textbf{Reuse DB-OK} & \textbf{Clean calls} \\
    \midrule
    \multirow{3}{*}{DeepSeek-V4-Flash self} & \ecart & 62 / 120 & 44 / 62 & 83 / 83 \\
     & \ecfull & 61 / 120 & 42 / 61 & 81 / 81 \\
     & \cellcolor{green!10}\textbf{\ecours} & \cellcolor{green!10}58 / 120 & \cellcolor{green!10}48 / 58 & \cellcolor{green!10}73 / 76 \\
    \midrule
    \multirow{3}{*}{GLM-5.3 $\to$ 72B} & \ecart & 81 / 120 & 22 / 81 & 55 / 187 \\
     & \ecfull & 85 / 120 & 23 / 85 & 94 / 116 \\
     & \cellcolor{green!10}\textbf{\ecours} & \cellcolor{green!10}76 / 120 & \cellcolor{green!10}32 / 76 & \cellcolor{green!10}82 / 111 \\
    \bottomrule
  \end{tabular}
\end{table}

\begin{table}[t]
  \centering
  \footnotesize
  \caption{Per-category database-semantic passes on $\tau^2$-bench retail over 120 trials per arm (40 tasks $\times$ 3 seeds). Write-covered tasks (60 trials) span \texttt{exch.} (24), \texttt{ret.} (15), \texttt{mod.} (15), and \texttt{canc.} (6); uncovered single-write categories (\texttt{addr.}~3, \texttt{pay.}~3, \texttt{u\_addr.}~6) total 12 trials. On GLM-5.3 $\to$ Qwen2.5-72B, \system raises \texttt{modify\_items} from 0/15 (\ecfull/\ecart) to 7/15 ($+46.7^{*}$ unadjusted 95\% CI) and the 17-task \texttt{modify\_items}+\texttt{multi} subset (51 trials) from 1/51 (\ecfull) to 12/51 ($+21.6^{*}$ [$+3.9, +41.2$]), tying \ecinst{} (12/51).}
  \label{tab:app_tau2_family}
  \setlength{\tabcolsep}{3.0pt}
  \begin{tabular}{@{}lcccccccc@{}}
    \toprule
    \textbf{Condition} & \textbf{exch.} & \textbf{ret.} & \textbf{mod.} & \textbf{canc.} & \textbf{read} & \textbf{multi} & \textbf{uncov.} & \textbf{Total} \\
    \textit{Trials per category} & \textit{24} & \textit{15} & \textit{15} & \textit{6} & \textit{12} & \textit{36} & \textit{12} & \textit{120} \\
    \midrule
    \multicolumn{9}{@{}l}{\textit{DeepSeek-V4-Flash (DeepSeek-V4-Flash library: \texttt{exch.}, \texttt{ret.}, \texttt{canc.} published)}} \\
    Zero-Shot (Stock 16) & 20 & 14 & 14 & 3 & 12 & 34 & 12 & 109 \\
    Zero-Shot (11 prim.) & 15 & 15 & 4 & 2 & 12 & 11 & 8 & 67 \\
    \ecinst & 17 & 15 & 7 & 2 & 12 & 13 & 9 & 75 \\
    \ecart & 18 & 14 & 10 & 2 & 12 & 21 & 8 & 85 \\
    \ecfull & 18 & 14 & 10 & 2 & 12 & 17 & 9 & 82 \\
    \rowcolor{green!10}\textbf{\ecours} & 18 & 15 & 8 & 3 & 12 & 29 & 9 & 94 \\
    \midrule
    \multicolumn{9}{@{}l}{\textit{GLM-5.3 $\to$ Qwen2.5-72B (GLM-5.3 library: \texttt{exch.}, \texttt{ret.}, \texttt{mod.} published)}} \\
    GLM-5.3 Zero-Shot (11) & 15 & 13 & 12 & 0 & 11 & 25 & 7 & 83 \\
    Zero-Shot (11 prim.) & 10 & 11 & 1 & 0 & 5 & 2 & 3 & 32 \\
    \ecinst & 10 & 11 & 2 & 1 & 5 & 10 & 3 & 42 \\
    \ecart & 8 & 12 & 0 & 0 & 4 & 0 & 4 & 28 \\
    \ecfull & 12 & 10 & 0 & 0 & 5 & 1 & 3 & 31 \\
    \rowcolor{green!10}\textbf{\ecours} & 12 & 9 & 7 & 0 & 4 & 5 & 4 & 41 \\
    \bottomrule
  \end{tabular}
\end{table}

\subsection{Exploratory Thresholded Routing Diagnostic}
\label{sec:app_threshold_diag}

\Cref{tab:mechanism_validation} compares nearest-neighbor evidence-membership routing in \system against an exploratory thresholded routing variant ($\mathrm{Jaccard} < 0.35$) on WorkBench Revisited under GLM-5.3 $\to$ Qwen2.5-72B.

\begin{table*}[t]
  \centering
  \footnotesize
  \caption{Nearest-neighbor routing in \system{} exceeds a thresholded routing variant on WorkBench Revisited under GLM-5.3 $\to$ Qwen2.5-72B (828 trials across 276 tasks and 3 seeds; Hard-47 covers 141 trials across 47 mismatched tasks). The exploratory thresholded variant routes queries with lexical Jaccard overlap $<0.35$, chosen from offline diagnostics, to \ecinst{} and otherwise augments \ecfull{} with argument-binding and cross-cluster contrast examples. $\Delta$ reports the thresholded variant minus each row with 95\% task-paired cluster bootstrap CIs (10,000 resamples); $^{*}$ marks intervals excluding zero.}
  \label{tab:mechanism_validation}
  \setlength{\tabcolsep}{3.0pt}
  \begin{tabular}{@{}lcccccc@{}}
    \toprule
    \textbf{Arm} & \textbf{SR (\%)} & \textbf{Pass / 828} & $\boldsymbol{\Delta}$ \textbf{[95\% CI]} & \textbf{Hard-47 (\%)} & \textbf{OutTok}$\downarrow$ & \textbf{Use (\$)}$\downarrow$ \\
    \midrule
    \ecart{} & 72.95 & 604/828 & $+7.00^{*}\;[+3.02, +10.99]$ & 13.48 (19/141) & 131.9 & 2.441 \\
    \emph{w/o} inline source & 76.57 & 634/828 & $+3.38\phantom{^{*}}\;[-0.48, +7.25]$ & 32.62 (46/141) & 230.3 & 2.519 \\
    \ecinst{} & 78.14 & 647/828 & $+1.81\phantom{^{*}}\;[-2.78, +6.28]$ & \textbf{50.35} (71/141) & 421.6 & \textbf{2.052} \\
    \ecfull{} & 78.26 & 648/828 & $+1.69\phantom{^{*}}\;[-1.81, +5.31]$ & 5.67 (8/141) & \textbf{116.0} & 2.920 \\
    Thresholded ($\mathrm{Jaccard}<0.35$) & 79.95 & 662/828 & -- & 31.91 (45/141) & 189.7 & 2.499 \\
    \rowcolor{green!10}\textbf{\ecours{} (routed)} & \textbf{81.28} & \textbf{673/828} & $-1.33\phantom{^{*}}$ & -- & 230.4 & 2.538 \\
    \bottomrule
  \end{tabular}
\end{table*}

\end{document}